%% file: main.tex
\documentclass[10pt,twocolumn,letterpaper]{article}

\usepackage[pagenumbers]{cvpr}      

\input{preamble}

\definecolor{cvprblue}{rgb}{0.21,0.49,0.74}
\usepackage[pagebackref,breaklinks,colorlinks,allcolors=cvprblue]{hyperref}

\def\confName{CVPR}
\def\confYear{2027}

\title{Remembering Faces for Long-Range Human Tracking}

\author{V\'aclav Knapp$^{1,2}$ \qquad Neerja Thakkar$^{1}$ \qquad Jitendra Malik$^{1}$\\
$^{1}$University of California, Berkeley \qquad $^{2}$Czech Technical University in Prague\\
}

\begin{document}
\raggedbottom
\makeatletter
\def\endabstract{\par\vspace{12pt}}
\makeatother
\twocolumn[{%
\renewcommand\twocolumn[1][]{#1}%
\maketitle
\begin{center}
    \centering
    \captionsetup{type=figure}
    \includegraphics[width=\textwidth]{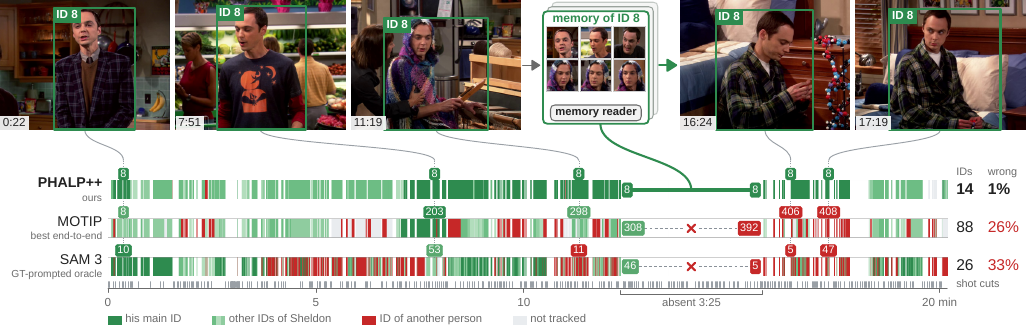}
    \captionof{figure}{\textbf{PHALP++ remembers who people are.}
    Tracking Sheldon through a full 20-minute episode of \textit{The Big Bang Theory}, with 354 shot cuts (ticks above the time axis), several changes of clothes and a 3minute, 25 second absence.
    \textit{Top:} PHALP++ keeps a memory of each identity's faces and appearance; when Sheldon returns, the memory links him back to his corresponding ID.
    \textit{Bottom:} the ID each tracker assigns him over time. Dark green is its main ID for him, light green his other IDs, and red an ID that mostly follows another person.
    PHALP++ uses 14 IDs and gives him another person's ID in only 1\% of his frames.
    MOTIP, the best end-to-end tracker, uses 88 IDs, is wrong in 26\% of his frames and gives him a new ID after the absence.
    SAM~3 is not a fair comparison: it is an oracle prompted with the ground-truth identities. Even so, it uses 26 IDs, is wrong in 33\% of his frames and after the absence gives him Leonard's ID.}
    \label{fig:teaser}
\end{center}
\vspace{-5pt}
}]
\input{sec/0_abstract}
\input{sec/1_intro}
\input{sec/2_related}
\input{sec/3_method}
\input{sec/4_experiments}
\input{sec/5_conclusion}
\input{sec/6_acknowledgement}
\input{sec/7_llm_statement}
{
    \small
    \bibliographystyle{ieeenat_fullname}
    \bibliography{main}
}

\input{sec/X_suppl}

\end{document}

%% file: preamble.tex
\usepackage{array}        
\usepackage{algorithm}
\usepackage{algorithmic}

\AtEndPreamble{
  \crefname{algorithm}{Alg.}{Algs.}
  \Crefname{algorithm}{Algorithm}{Algorithms}
}

\newcommand{\jitendra}[1]{}
\newcommand{\vaclav}[1]{}
\newcommand{\neerja}[1]{}

%% file: sec/0_abstract.tex
\begin{abstract}
Multi-person tracking in long, edited video is a problem of identity rather than motion.
Modern trackers propagate identities through spatiotemporal continuity, and do so well; but every shot boundary and every long
absence severs that thread, and the tracker must then answer not \emph{where} a person will be, but \emph{who} they are.
We present PHALP++, an extension of the PHALP 3D human tracker with three additions: a face identity cue in the association
cost; a persistent per-identity memory of the clearest faces and the most recent body appearances; and a memory decision stage,
invoked at shot boundaries and re-identifications, in which a learned reader weighs the whole memory of every candidate
while a transparent rule bounds which links it may make.
On a TV series and two feature films, PHALP++ keeps identities far more consistently than recent end-to-end trackers
(strict IDF1 77.8 vs.\ 30.9 on \emph{The Big Bang Theory}, 78.2 vs.\ 59.1 on \emph{Hannah and Her Sisters}, 36.1 vs.\ 12.1 on
\emph{Titanic}), exceeds a SAM~3 oracle prompted with ground-truth identities on two of the three, and remains the best non-oracle method on PoseTrack21.\looseness=-1
\end{abstract}

%% file: sec/1_intro.tex
\section{Introduction}
\label{sec:introduction}

Humans are remarkably good at recognizing people.
A dedicated region of the ventral temporal cortex, the fusiform face area, responds selectively to faces and supports the rapid,
seemingly effortless identification that lets us follow a friend through a crowd or pick up a conversation after an
interruption~\cite{kanwisher1997fusiform}.
This ability is more than face detection: it is a \emph{memory-backed identity system} that links the current percept to a stored
representation and tolerates changes of viewpoint, lighting, expression and elapsed time.
Multi-person tracking in video demands exactly this capability, yet most modern trackers operate without it.
They propagate identity through spatiotemporal continuity, linking detections that are close in space and time, and perform
well in short, unedited clips where that assumption holds.
In long, edited video every shot change severs the spatiotemporal thread, and the tracker faces a harder question: not
\emph{where} this person will be in the next frame, but \emph{who} this person is, given everything seen so far.

Tracking across shot boundaries is a longstanding challenge.
Classical approaches relied on 2D bounding-box overlap and simple appearance histograms, which degrade quickly under camera motion
and viewpoint change~\cite{Bewley_2016, wojke2017simpleonlinerealtimetracking}.
Later work moved to richer representations: re-identification features learned on pedestrian
datasets~\cite{wojke2017simpleonlinerealtimetracking}, graph-based association over longer temporal
windows~\cite{cetintas2023unifyingshortlongtermtracking}, and transformer architectures that jointly model detection and
association~\cite{meinhardt2022trackformermultiobjecttrackingtransformers, zeng2022motrendtoendmultipleobjecttracking}.
PHALP~\cite{rajasegaran2021trackingpeoplepredicting3d} advanced this line by lifting tracking into 3D: it recovers per-person
appearance textures, SMPL body poses and 3D locations, then predicts them forward in time to bridge short occlusions.
This multi-modal, predictive framework achieves strong results on standard benchmarks, but its core assumption, that location and
velocity extrapolate smoothly, breaks down at shot boundaries, where the camera may jump to a different angle, scene or moment.
At these discontinuities PHALP has no way to recall the identities it has already seen.

We address this limitation by giving PHALP the two ingredients that make human re-identification robust: a discriminative identity
cue and a persistent memory.
For the identity cue, we integrate AdaFace~\cite{kim2023adafacequalityadaptivemargin} face embeddings into the association cost as a
bounded, quality-weighted factor; the face is highly specific to an individual and complements the body-level appearance and pose
cues that PHALP already uses.
For memory, we equip each track with a quality-aware memory bank that retains the best face and appearance observations of its
lifetime.
At shot boundaries, found by an off-the-shelf shot detector, and whenever a person must be re-identified after an absence, the
tracker matches detections against these memories.
A hand-set rule decides which links are admissible, and a small learned memory reader, which sees the similarities of a detection
to every stored face and appearance of a candidate together with when and where they were observed, estimates how likely each
candidate is and or if the person is new.
On a TV series and two feature films, our system, PHALP++ raises strict IDF1 over PHALP from 26.3 to 77.8 on \emph{The Big Bang Theory},
from 62.9 to 78.2 on \emph{Hannah and Her Sisters} and from 2.4 to 36.1 on \emph{Titanic}, far above recent end-to-end trackers
with long-term memory, and above a SAM~3 oracle prompted with ground-truth identities on the first two.
On PoseTrack21, where sequences are short and continuous, it remains the best non-oracle method, so the identity machinery does not
harm ordinary tracking.

Our contributions are as follows:
\begin{enumerate}
  \item A face identity cue for PHALP's association cost, bounded and weighted by face quality, and a per-identity memory of the
        clearest faces and the most recent body appearances that survives absences of any length.
  \item A memory decision stage for shot boundaries and re-identification, in which a small learned reader (86k parameters) weighs
        the complete memory of every candidate while an interpretable rule bounds the links makes.
  \item A long-range evaluation on a TV series and two feature films, with a strict protocol for partially labelled video, showing
        that identities are lost at cuts and absences rather than within shots.
\end{enumerate}

%% file: sec/2_related.tex
\section{Related Work}
\label{sec:related-work}

\paragraph{Tracking.}
Multi-object tracking has been studied extensively~\cite{Ciaparrone_2020, Luo_2021,
dendorfer2020motchallengebenchmarksinglecameramultiple}.
Most methods follow tracking-by-detection and associate detections across frames with 2D location and motion
cues~\cite{Bewley_2016, zhang2022bytetrackmultiobjecttrackingassociating, cao2023observationcentricsortrethinkingsort}, appearance
features~\cite{wojke2017simpleonlinerealtimetracking, du2023strongsortmakedeepsortgreat, aharon2022botsortrobustassociationsmultipedestrian},
or both~\cite{Zhang_2021,yang2024hybridsortweakcuesmatter}.
They perform well in continuous video, but their motion assumptions fail at shot boundaries, where viewpoint, framing and time
change at once.
End-to-end trackers instead propagate track queries through a transformer
decoder~\cite{meinhardt2022trackformermultiobjecttrackingtransformers, zeng2022motrendtoendmultipleobjecttracking,
zhang2023motrv2bootstrappingendtoendmultiobject}.
Recent variants add explicit memory for longer horizons: MeMOTR~\cite{gao2024memotrlongtermmemoryaugmentedtransformer} augments
each track query with a long-term memory, SambaMOTR~\cite{segu2025samba} models all tracklets jointly with synchronised
state-space models, and MOTIP~\cite{gao2025motip} treats association as predicting an identity label from a window of past
trajectories.
Graph-based methods associate over longer windows offline~\cite{cetintas2023unifyingshortlongtermtracking}.
These methods are trained on continuous benchmarks such as DanceTrack~\cite{sun2022dancetrack}; their memories span seconds and do
not survive a shot change, which invalidates every temporal cue at once.
We compare against MOTIP, MeMOTR and SambaMOTR.
SAM~3~\cite{carion2026sam3segmentconcepts} propagates prompted objects with a streaming memory, but it is told \emph{whom} to
follow; we use it with ground-truth prompts as an oracle that separates identity propagation from identity assignment.

\paragraph{3D human representations and tracking.}
Estimating 3D human pose and shape from monocular images has a long history~\cite{Bregler1998TrackingPW}.
Many recent approaches build on the SMPL body model~\cite{10.1145/2816795.2818013}, regressing its parameters from a single
image~\cite{kanazawa2018endtoendrecoveryhumanshape, kocabas2021pareattentionregressor3d,kolotouros2019learningreconstruct3dhuman} or
from video~\cite{kanazawa2019learning3dhumandynamics,kocabas2020vibevideoinferencehuman}, and transformer-based architectures
have further improved single-image reconstruction~\cite{goel2023humans4dreconstructingtracking}.
For tracking, the key insight is that 3D appearance, pose and location are substantially stronger cues than 2D boxes alone.
PHALP~\cite{rajasegaran2021trackingpeoplepredicting3d} lifts each detection into a canonical UV texture, an SMPL pose and a 3D
location, predicts them forward in time, and associates with the Hungarian algorithm; 4DHumans~\cite{goel2023humans4dreconstructingtracking}
upgraded the reconstruction backbone while keeping this framework.
PHALP's original paper noted that shot changes can be handled by dropping location from the cost and relying on appearance and
pose alone.
We keep PHALP's association within shots and add what it lacks across them: a face identity cue, a persistent identity memory, and
a learned reader of that memory for shot boundaries and re-identification.

\paragraph{Person identity in edited video, faces and re-identification.}
Identifying recurring characters across the shots of TV and film has been approached from several angles: probabilistic person
identification with weak supervision~\cite{6247986}, face-track clustering with an unknown number of
identities~\cite{tapaswi2019videofaceclusteringunknown}, multi-modal clustering of face, body and voice~\cite{brown2021facebodyvoicevideo},
automatic character naming through subtitle alignment~\cite{Everingham2006HelloMN,Sivic2009WhoAY}, and large-scale movie
understanding datasets~\cite{huang2020movienetholisticdatasetmovie}.
These works target offline clustering rather than online tracking; we use their annotations (VPCD, MovieNet) for evaluation.
Face embeddings trained with angular-margin losses~\cite{Deng_2022,wang2018cosfacelargemargincosine,liu2018spherefacedeephypersphereembedding}
are highly discriminative; we use AdaFace~\cite{kim2023adafacequalityadaptivemargin}, whose quality-adaptive margin suits the
low-resolution, off-angle faces of film, with SCRFD~\cite{guo2022scrfd} detection.
Quality-aware aggregation~\cite{liu2017qualityawarenetworkset}, which weights observations by their reliability, shares the idea
behind our face memory.
When no face is visible, re-identification embeddings provide body-level evidence; we use CLIP-ReID~\cite{li2023clipreid} trained
on MSMT17~\cite{wei2018msmt17}.

PHALP++ brings this identity-centric view of video person recognition into online 3D tracking, with a memory of faces and body
appearance that a learned reader consults whenever continuity breaks.

%% file: sec/3_method.tex
\section{Method}
\label{sec:method}

\begin{figure}[t]
\centering
\includegraphics[width=\linewidth]{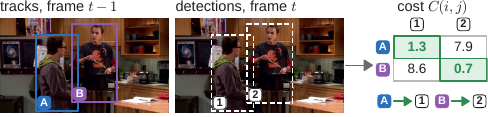}
\caption{\textbf{Intra-shot association.} Within a shot, every track (A, B; frame $t-1$) is compared with every detection of
frame $t$ (1, 2) by PHALP's cost over appearance, pose, location and nearness, times a bounded face factor computed against the
track's face memory (\crefrange{eq:cost}{eq:mface}), and the Hungarian algorithm matches them. Frames from TBBT S01E04;
costs are illustrative.}
\label{fig:intra_shot}
\end{figure}

\begin{figure}[t]
\centering
\includegraphics[width=\linewidth]{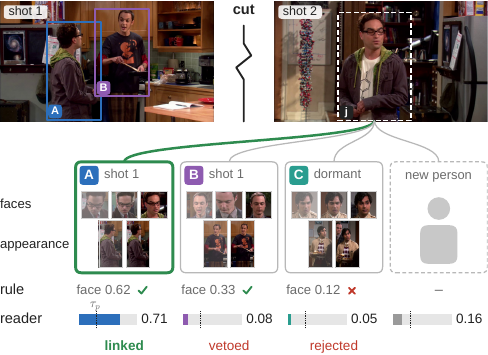}
\caption{\textbf{Cross-shot association.} At a shot boundary, a detection is matched to stored identities through their
memories. A link needs both the hand-set rule and the memory reader: B passes the rule on one weak face match but is vetoed by the
reader; C is rejected by the rule. Frames from TBBT S1E4.}
\label{fig:cross_shot}
\end{figure}

Our goal is to keep person identities consistent over long, edited videos, where shot changes, occlusions and absences of minutes
break the spatiotemporal continuity that most trackers rely on.
We build on PHALP~\cite{rajasegaran2021trackingpeoplepredicting3d}, an online tracker that lifts every detected person to a 3D
representation, predicts it forward in time, and associates detections to tracks with the Hungarian
algorithm~\cite{Kuhn1955TheHM}.
PHALP++ keeps this machinery for continuous footage and adds what it lacks across discontinuities: a face identity cue
(\cref{sec:face}), a persistent per-identity memory (\cref{sec:memory}), and a memory decision stage that is invoked at shot
boundaries and whenever a person must be re-identified after an absence, with a small learned network that reads the memory
(\cref{sec:decisions,sec:reader}).
\Crefrange{fig:intra_shot}{fig:reader} illustrate the two association regimes and the memory reader;
\cref{alg:tracking,alg:memory} summarise one frame and one memory decision.
Hyperparameters are written as symbols; their values, and implementation choices not needed to follow the method, are
collected in \cref{sec:supp_impl} (\cref{tab:hparams}).

\subsection{Per-frame perception}
\label{sec:perception}

\paragraph{Detection and shot boundaries.}
People are detected with YOLO11x-seg~\cite{yolo11_ultralytics}, which also provides instance masks.
Shot boundaries are detected with TransNetV2~\cite{soucek2020transnetv2} in a pass over the video before tracking starts; this is
the only non-causal component of the system (\cref{sec:supp_causal}).
We write $s_t\in\{0,1\}$ for the boundary flag of frame $t$.

\paragraph{3D human representation.}
As in PHALP, each detection is processed by HMAR~\cite{rajasegaran2021tracking}, which yields a UV texture map of the body surface
(appearance $\mathbf{u}$), SMPL~\cite{10.1145/2816795.2818013} pose parameters $\boldsymbol{\theta}$, and the 2D root-joint location
and depth that define location and nearness.
Each track predicts its next state from its recent observations: pose with PHALP's temporal transformer, location and depth with
per-track regressions whose prediction intervals $c_{xy}, c_{n}$ quantify uncertainty, and appearance as a running average of the
texture maps.

\paragraph{Faces.}
Faces are detected inside each body crop with SCRFD~\cite{guo2022scrfd}, aligned from five landmarks, and embedded with
AdaFace~\cite{kim2023adafacequalityadaptivemargin}, giving a unit-norm embedding $\hat{\mathbf{f}}_j\in\mathbb{R}^{512}$.
Faces and bodies are paired one-to-one by a geometric test on position, relative size and mask coverage.
Every face receives a quality
\begin{equation}
  q_j = p_{\mathrm{det}} \cdot \sigma_{\mathrm{size}} \cdot \sigma_{\mathrm{frontal}} \in [0,1],
  \label{eq:quality}
\end{equation}
the product of the detector confidence, a size factor that grows with the face's pixel height, and a frontality factor computed
from the position of the nose between the eyes (1 for frontal, 0 for profile).
A detection without an assigned face has $q_j=0$.

\paragraph{Body re-identification embedding.}
For the memory, every detection is also embedded with CLIP-ReID~\cite{li2023clipreid} (ViT-B/16 fine-tuned on
MSMT17~\cite{wei2018msmt17}), which gives a unit-norm vector $\hat{\mathbf{a}}_j\in\mathbb{R}^{1280}$.
HMAR's texture map remains the appearance cue inside shots; CLIP-ReID is used only by the memory, where the person's pose and
viewpoint may have changed completely.

\subsection{Intra-shot association with a face cue}
\label{sec:face}

On frames without a shot boundary ($s_t=0$), every live track $i$ is compared with every detection $j$ by PHALP's multiplicative
cost, extended with a face factor:
\begin{equation}
\begin{split}
  C(i,j) =\; & \bigl(1+\beta_{T}\, d_{\mathrm{tex}}\bigr)\,
               \bigl(1+\beta_{P}\, \min(d_{\mathrm{pose}}, 1.5)\bigr) \\
          & \times \exp\!\Bigl(\frac{d_{xy}}{\beta_{L}\,(0.1+\tanh c_{xy})}\Bigr) \\
          & \times \exp\!\Bigl(\frac{|\log(z_i/z_j)|}{\beta_{N}\,(0.1+\tanh c_{n})}\Bigr)\,
               m_{\mathrm{face}}(i,j),
\end{split}
\label{eq:cost}
\end{equation}
where $d_{\mathrm{tex}}$, $d_{\mathrm{pose}}$, $d_{xy}$ and $z$ are PHALP's texture, pose, root-location and depth terms between
the track's prediction and the detection (definitions and weights $\beta$ in \cref{sec:supp_modalities}).
The face factor compares the detection's face with the best match among the faces stored in the track's memory
(\cref{sec:memory}):
\begin{equation}
\begin{gathered}
  m_{\mathrm{face}}(i,j) = \mathrm{clip}\Bigl(1 - \beta_{F}\, w(q_j)\,\bigl(s_{ij}-\tfrac12\bigr),\; \tfrac12,\; \tfrac32\Bigr), \\
  s_{ij} = \max_{k\in\mathcal{F}_i} \hat{\mathbf{f}}_{i,k}^{\!\top}\hat{\mathbf{f}}_j ,
\end{gathered}
\label{eq:mface}
\end{equation}
with a quality weight $w(q)=\mathrm{clip}\bigl((q-q_0)/(q_1-q_0),\,0,\,1\bigr)$ that is 0 for unusable and 1 for clear faces.
A confident match ($s_{ij}$ well above $0.5$) can halve the cost and a confident mismatch can increase it by 50\%, but the face never
decides alone: without a usable face on the detection ($q_j<q_0$) or on the track, the factor is 1 and the cost reduces to PHALP's.
Matches are found with the Hungarian algorithm on $C$; implausible pairs are rejected, new tracks are tentative until they have
been matched in $n_{\mathrm{conf}}$ frames, and an unmatched detection that overlaps a live track does not start a new one
(\cref{sec:supp_impl}).

\subsection{Identity memory}
\label{sec:memory}

Every identity $i$ carries a memory $\mathcal{M}_i=(\mathcal{F}_i,\mathcal{A}_i)$ that persists while the track is not visible,
including after it has been retired.
The \emph{face bank} $\mathcal{F}_i$ holds up to $K_F$ face embeddings with their quality and time, and the
\emph{appearance bank} $\mathcal{A}_i$ the $K_A$ most recent CLIP-ReID embeddings.
After every association of a detection $j$ to identity $i$ at frame $t$,
\begin{align}
  \mathcal{F}_i &\leftarrow \operatorname{top}_{K_F}^{\,q}\bigl(\mathcal{F}_i \cup \{(\hat{\mathbf{f}}_j, q_j, t)\}\bigr) \notag\\
  &\qquad\qquad\text{if } q_j\geq q_F \wedge \textsc{Exclusive}(i,j), \label{eq:banks}\\
  \mathcal{A}_i &\leftarrow \operatorname{last}_{K_A}\bigl(\mathcal{A}_i \oplus \hat{\mathbf{a}}_j\bigr), \notag
\end{align}
where $\operatorname{top}^{\,q}_{K}$ keeps the $K$ highest-quality entries after merging near-duplicates
(cosine $\geq\delta_{\mathrm{dup}}$), so that $\mathcal{F}_i$ converges to the clearest views of the track's
lifetime, however old, while $\mathcal{A}_i$ follows changes of clothing visibility and viewpoint.
$\textsc{Exclusive}(i,j)$ holds unless the face of $j$ is clearly more similar to the bank of another identity matched in the
same frame, $\max_{i'\neq i}(s_{i'j}-s_{ij})\geq\delta_x$ with $s_{i'j}\geq s_x$; the detection then stays matched but its face is
not stored, so that one association error cannot contaminate a memory.
Crops that overlap another detection (IoU $\geq\iota_A$) are not stored in $\mathcal{A}_i$.

\subsection{Memory decisions}
\label{sec:decisions}

\paragraph{Track states.}
A track that misses a detection is \emph{lost}. A confirmed track not re-found at a shot boundary is \emph{dormant} and
leaves intra-shot matching, since its spatial state belongs to another shot.
A track unseen for $T_{\mathrm{lost}}$ frames is deleted, or, if confirmed with $|\mathcal{F}_i|\geq1$, \emph{retired} to a gallery
$\mathcal{R}$ ($|\mathcal{R}|\leq R_{\max}$) that keeps $\mathcal{M}_i$ but no spatial state.

\paragraph{Memory matching.}
The memory decision (\cref{alg:memory}) runs (i) at a shot boundary, $s_t=1$, for every detection against all tracks
including dormant ones, and (ii) on every frame for the detections left unmatched, against the lost tracks and $\mathcal{R}$
(re-identification).
With $s_{ij}$ the best face similarity of \cref{eq:mface} and
$a_{ij}=\max_{\mathbf{a}\in\mathcal{A}_i}\mathbf{a}^{\!\top}\hat{\mathbf{a}}_j$ the best appearance similarity, a pair is
admissible iff
\begin{equation}
\begin{aligned}
  &\textsc{Admissible}(i,j,\tau_f)= \\
  &\quad\begin{cases}
    [\,s_{ij}\geq\tau_f\,] & \text{if } \mathcal{F}_i\neq\emptyset \text{ and } q_j\geq q_{\min},\\
    [\,s_t=1 \,\wedge\, a_{ij}\geq\tau_a\,] & \text{otherwise},
  \end{cases}
\end{aligned}
\label{eq:admissible}
\end{equation}
with a stricter threshold at re-identification than at a boundary, $\tau_f^{r}>\tau_f^{b}$: two usable
faces that disagree reject the pair outright, and appearance alone can link only at a shot boundary.
The memory reader (\cref{sec:reader}) then scores every candidate of the decision, admissible or not, and a softmax over
these candidates and a ``new person'' option gives each pair a probability $p_{ij}$ and each detection a probability
$p_{\emptyset j}$ of being new.
Only admissible pairs with $p_{ij}\geq\tau_p$ can be linked; they are committed greedily in decreasing $p_{ij}$, one
detection per identity, re-anchoring the identity at the new detection or reviving a retired one with its original id.
The reader can therefore veto and re-rank admissible links but never create one the rule rejects.
An inadmissible candidate still takes probability mass from the others, so strong evidence for it (for instance a match on
body appearance alone at re-identification) lowers $p_{ij}$ for the admissible candidates and can veto their links.

\paragraph{Young-track absorption.}
A person who reappears without a usable face first receives a new track $u$.
If within its first $T_{\mathrm{young}}$ frames
\begin{equation}
    \operatorname{mean}\,\operatorname{top}_3\bigl\{\max_{k\in\mathcal{F}_i}\hat{\mathbf{f}}_k^{\!\top}\hat{\mathbf{f}}_l \;:\; l\in\mathcal{F}_u\bigr\}\;\geq\;\tau_y
  \label{eq:absorb}
\end{equation}
for an identity $i$ that was already lost when $u$ started, $u$ is absorbed into $i$  (its already-emitted frames are
relabelled).
Together with PHALP's retroactive output of a newly confirmed track's first frames, this is the only revision of past output.

\subsection{Learned memory reader}
\label{sec:reader}

\begin{figure}[t]
\centering
\includegraphics[width=\linewidth]{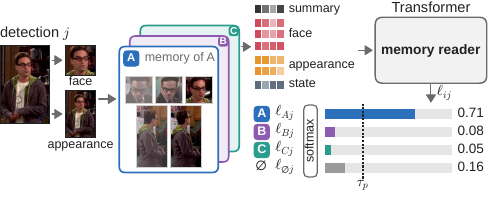}
\caption{\textbf{The memory reader in one decision.} The detection is compared with every entry of a candidate's memory, and a
small Transformer turns these comparisons into a probability over the candidates and a new person. A link needs the hand-set
rule and $p_{ij}\geq\tau_p$ (\cref{eq:link}). Same decision as \cref{fig:cross_shot}; values are illustrative.}
\label{fig:reader}
\end{figure}

The rule of \cref{eq:admissible} reduces a memory to one statistic, its maximum similarity, and cannot weigh how many
good views support a match, how old they are, or whether a face is missing because the person turned away.
We therefore learn a small model that reads the whole memory of a candidate (\cref{fig:reader}).

\paragraph{Inputs.}
For candidate $i$ and detection $j$ at frame $t$, the reader receives one token per memory entry and one state token,
\begin{equation}
  \mathcal{X}_{ij} \;=\; \bigl\{\boldsymbol{\phi}_{\!F}(k,j)\bigr\}_{k\in\mathcal{F}_i}
  \;\cup\; \bigl\{\boldsymbol{\phi}_{\!A}(k,j)\bigr\}_{k\in\mathcal{A}_i}
  \;\cup\; \bigl\{\boldsymbol{\phi}_{S}(i,j)\bigr\}.
  \label{eq:tokens}
\end{equation}
A face token $\boldsymbol{\phi}_{\!F}\in\mathbb{R}^7$ carries the cosine $\hat{\mathbf{f}}_k^{\!\top}\hat{\mathbf{f}}_j$ with
the qualities, ages and relative sizes of the two faces and a same-shot flag; an appearance token
$\boldsymbol{\phi}_{\!A}\in\mathbb{R}^3$ carries the cosine of the PCA-projected CLIP-ReID embeddings, the age and the same-shot
flag; the state token $\boldsymbol{\phi}_{S}\in\mathbb{R}^{16}$ summarises the track and the detection (full list in
\cref{sec:supp_reader}).
The reader sees similarities, never embeddings, so it is independent of the identities in its training data and one model serves
every dataset.

\paragraph{Architecture.}
Each token is embedded by a type-specific MLP, a learned summary token is prepended, and two Transformer encoder layers attend
over the set.
The summary output gives the pair logit, a linear head on four detection features $\mathbf{d}_j$ gives the ``new person'' logit,
and a softmax over all candidate identities $\mathcal{G}_j$ of the detection's decision (all tracks at a boundary, the lost
tracks and $\mathcal{R}$ at re-identification; \cref{alg:tracking}), admissible or not, gives the probabilities:
\begin{equation}
\begin{gathered}
  \ell_{ij} = \mathrm{MLP}_{\mathrm{out}}\bigl(\mathrm{Enc}(\mathcal{X}_{ij})_{\Sigma}\bigr),
  \qquad
  \ell_{\emptyset j} = \mathbf{w}^{\!\top}\mathbf{d}_j + b, \\
  p_{ij} = \frac{e^{\ell_{ij}}}{e^{\ell_{\emptyset j}} + \sum_{i'\in\mathcal{G}_j} e^{\ell_{i'j}}}.
\end{gathered}
\label{eq:softmax}
\end{equation}
The model has 86k parameters and runs on the CPU.

\paragraph{Training.}
A \emph{decision} is a labelled detection $j$ that follows a shot boundary or whose identity was not visible in the previous
frame, together with the memories of all identities seen before, re-simulated exactly as the tracker builds them online.
With $\mathcal{Y}_j\subseteq\mathcal{G}_j\cup\{\emptyset\}$ the candidates that carry the correct identity ($\mathcal{Y}_j=\{\emptyset\}$ if none
does), the loss over the set of decisions $\mathcal{D}$ is
\begin{equation}
  \mathcal{L} = -\frac{1}{|\mathcal{D}|}\sum_{j\in\mathcal{D}} \log \sum_{i\in\mathcal{Y}_j} p_{ij},
  \label{eq:loss}
\end{equation}
which trains exactly the ranking the reader performs at test time: the candidates of one decision against each other and against
a new identity.
Decisions come from tracker runs on 348 training sequences from ten datasets, disjoint from every benchmark clip
(\cref{sec:benchmarks}), keyed both by ground-truth identity (clean memories) and by the tracker's own ids (fragmented memories, as at test time),
with augmented boundary decisions and re-identifications after long gaps (sizes and details in \cref{sec:supp_reader}).

\paragraph{Why the reader only vetoes and re-ranks.}
A link $(i,j)$ is made iff
\begin{equation}
  \textsc{Admissible}(i,j,\tau_f)\;\wedge\;p_{ij}\geq\tau_p
  \label{eq:link}
\end{equation}
(\cref{alg:memory}).
Long absences are rare in the training data and some test domains differ from every training domain, so the interpretable rule
bounds the damage of a confident mistake on unfamiliar footage, while the reader still decides the hard cases: which of several
admissible identities is correct, and when a weakly supported link should give way to a new identity
(\cref{sec:results_reader}).

\begin{algorithm}[t]
\caption{PHALP++ on frame $t$. $\mathcal{I}(M)$, $\mathcal{D}(M)$: identities and detections in $M$.}
\label{alg:tracking}
\small
\begin{algorithmic}[1]
\REQUIRE $I_t$, $s_t$, tracks $\mathcal{T}$, retired $\mathcal{R}$
\STATE $\mathcal{D}_t\gets\textsc{Perceive}(I_t)$
\IF{$s_t=1$}
  \STATE $M\gets\textsc{MemoryMatch}(\mathcal{D}_t,\mathcal{T},\tau_f^{b})$
  \STATE $\textsc{Dormant}(\mathcal{T}\setminus\mathcal{I}(M))$
  \STATE $\mathcal{G}\gets\mathcal{R}$
\ELSE
  \STATE $M\gets\textsc{Hungarian}(C)$ \COMMENT{\cref{eq:cost}}
  \STATE $\mathcal{G}\gets\textsc{Lost}(\mathcal{T})\cup\mathcal{R}$
\ENDIF
\STATE $M\gets M\cup\textsc{MemoryMatch}(\mathcal{D}_t\setminus\mathcal{D}(M),\mathcal{G},\tau_f^{r})$
\STATE $\textsc{Update}(M)$ \COMMENT{\cref{eq:banks}}
\STATE $\textsc{NewTracks}(\mathcal{D}_t\setminus\mathcal{D}(M))$
\STATE $\textsc{Absorb}(\mathcal{T})$ \COMMENT{\cref{eq:absorb}}
\STATE $\textsc{Retire}(\mathcal{T},\mathcal{R})$
\end{algorithmic}
\end{algorithm}

\begin{algorithm}[t]
\caption{$\textsc{MemoryMatch}(\mathcal{D},\mathcal{G},\tau_f)$}
\label{alg:memory}
\small
\begin{algorithmic}[1]
\STATE $p\gets\textsc{Reader}(\mathcal{G},\mathcal{D})$ \COMMENT{\cref{eq:softmax}}
\STATE $\mathcal{P}\gets\{(i,j):\textsc{Admissible}(i,j,\tau_f)\wedge p_{ij}\geq\tau_p\}$
\STATE $M\gets\emptyset$
\FORALL{$(i,j)\in\mathcal{P}$ by decreasing $p_{ij}$}
  \STATE \textbf{if} $i\notin\mathcal{I}(M)\wedge j\notin\mathcal{D}(M)$ \textbf{then} $M\gets M\cup\{(i,j)\}$
\ENDFOR
\RETURN $M$
\end{algorithmic}
\end{algorithm}

%% file: sec/4_experiments.tex
\section{Experiments}
\label{sec:results}

We evaluate on videos in which identities leave and return (a TV series and two feature films), on a standard continuous benchmark
(PoseTrack21), and on a dataset that the end-to-end trackers were trained for (DanceTrack).
Every method runs once per clip 
for all datasets.

\subsection{Benchmarks}
\label{sec:benchmarks}

The three edited benchmarks hold 197 clips and 727 minutes of video, with clips of 1 to 30 minutes and two full 20-minute episodes.
\Cref{tab:datasets,tab:cliplengths} in \cref{sec:supp_benchmarks} give the sizes and clip lengths of all five benchmarks.
Three are edited videos in which people leave and return: TBBT, 34 clips of two full episodes of \emph{The Big Bang Theory}
labelled with VPCD~\cite{brown2021facebodyvoicevideo}; \emph{Hannah}, 83 clips of up to 20 minutes from the film \emph{Hannah and
Her Sisters} labelled by~\cite{ozerov2013hannah}; and Titanic, 80 clips of up to 30 minutes from the film, labelled on keyframes by
MovieNet~\cite{huang2020movienetholisticdatasetmovie}, of which we report the 29 with at least 50 labelled boxes
(\cref{sec:supp_titanic}).
PoseTrack21~\cite{doering2022posetrack21} and DanceTrack~\cite{sun2022dancetrack} are continuous.
The memory reader is trained on 348 sequences from ten datasets, including other parts of \emph{Hannah and Her Sisters} and other
TBBT episodes; none shares frames with a benchmark clip.

\subsection{Protocol and compared methods}

\paragraph{Metrics.}
We report \emph{strict} IDF1, which scores each predicted track only on the frames where the labelled identity it covers most
often is labelled, so that correctly tracked unlabelled extras are not penalised, and HOTA~\cite{luiten2021hota} with the official
TrackEval code on all predictions.
\emph{Hannah} labels face and upper-body boxes, so there a predicted box matches a label if it contains at least half of it (IoB).
All numbers are means over clips with 95\% bootstrap intervals; \cref{sec:supp_protocol} gives the full protocol.

\paragraph{Compared methods.}
We compare with PHALP~\cite{rajasegaran2021trackingpeoplepredicting3d}, PHALP with the face factor of \cref{eq:mface} but no memory
(\emph{PHALP + face cue}), PHALP++ with the memory decisions taken by the hand-set rule alone (\emph{w/o memory reader}), and 
end-to-end trackers MOTIP~\cite{gao2025motip}, MeMOTR~\cite{gao2024memotrlongtermmemoryaugmentedtransformer} and
SambaMOTR~\cite{segu2025samba} (details in \cref{sec:supp_methods}).
\emph{SAM 3}~\cite{carion2026sam3segmentconcepts} is not a fair competitor but an oracle: every identity is prompted with its
ground-truth box when it first appears, so it never has to detect people or decide who is new; it is never re-prompted.

\subsection{Main results}
\label{sec:results_main}

\begin{table*}[t]
\centering
\small
\caption{Strict IDF1 (\%) on the five benchmarks, mean over clips with 95\% bootstrap intervals, and HOTA (\%) computed with
the official TrackEval code on all predictions (mean over clips; \emph{Hannah} with the IoB criterion of strict IDF1, Titanic on its
labelled keyframes). Best non-oracle method in bold.
All metrics (MOTA, IDP, IDR, ID switches, precision, recall, DetA, AssA) are in \cref{tab:full}.}
\label{tab:main}
\setlength{\tabcolsep}{4pt}
\resizebox{\linewidth}{!}{%
\begin{tabular}{@{}l l c l c l c l c l c@{}}
\toprule
& \multicolumn{2}{c}{TBBT} & \multicolumn{2}{c}{Hannah} & \multicolumn{2}{c}{Titanic} & \multicolumn{2}{c}{PoseTrack21} & \multicolumn{2}{c}{DanceTrack} \\
\cmidrule(lr){2-3}\cmidrule(lr){4-5}\cmidrule(lr){6-7}\cmidrule(lr){8-9}\cmidrule(l){10-11}
Method & \multicolumn{1}{c}{IDF1} & HOTA & \multicolumn{1}{c}{IDF1} & HOTA & \multicolumn{1}{c}{IDF1} & HOTA & \multicolumn{1}{c}{IDF1} & HOTA & \multicolumn{1}{c}{IDF1} & HOTA \\
\midrule
PHALP++ (ours) & \textbf{77.8} {\scriptsize[73,82]} & \textbf{55.5} & \textbf{78.2} {\scriptsize[75,81]} & \textbf{62.4} & \textbf{36.1} {\scriptsize[30,42]} & \textbf{30.2} & \textbf{72.4} {\scriptsize[69,76]} & \textbf{62.3} & 59.6 {\scriptsize[53,66]} & 55.1 \\
PHALP++ w/o reader & 56.8 {\scriptsize[51,62]} & 45.1 & 76.0 {\scriptsize[72,80]} & 58.2 & 27.4 {\scriptsize[23,32]} & 25.6 & 69.2 {\scriptsize[66,73]} & 61.3 & 51.5 {\scriptsize[44,59]} & 49.8 \\
PHALP + face cue & 29.6 {\scriptsize[26,34]} & 28.6 & 66.6 {\scriptsize[63,70]} & 55.3 & 2.1 {\scriptsize[1,5]} & 17.3 & 70.8 {\scriptsize[67,74]} & 61.4 & 55.6 {\scriptsize[50,61]} & 51.8 \\
PHALP & 26.3 {\scriptsize[23,30]} & 27.4 & 62.9 {\scriptsize[59,67]} & 53.3 & 2.4 {\scriptsize[1,5]} & 17.2 & 69.6 {\scriptsize[66,73]} & 60.5 & 48.6 {\scriptsize[43,54]} & 46.5 \\
\addlinespace[2pt]
MOTIP & 30.1 {\scriptsize[25,35]} & 24.2 & 58.2 {\scriptsize[54,63]} & 46.5 & 6.1 {\scriptsize[3,10]} & 19.4 & 65.7 {\scriptsize[62,70]} & 56.8 & \textbf{72.1} {\scriptsize[65,79]} & \textbf{65.3} \\
MeMOTR & 29.9 {\scriptsize[26,35]} & 23.8 & 59.1 {\scriptsize[56,63]} & 48.5 & 10.8 {\scriptsize[7,16]} & 17.4 & 69.4 {\scriptsize[66,73]} & 58.9 & 70.8 {\scriptsize[64,78]} & 64.9 \\
SambaMOTR & 30.9 {\scriptsize[26,36]} & 25.0 & 54.9 {\scriptsize[51,59]} & 46.9 & 12.1 {\scriptsize[8,17]} & 18.9 & 66.6 {\scriptsize[63,70]} & 57.9 & 67.9 {\scriptsize[60,76]} & 63.0 \\
\midrule
SAM 3 (oracle) & 74.1 {\scriptsize[67,81]} & 41.0 & 70.8 {\scriptsize[66,75]} & 44.3 & 43.1 {\scriptsize[33,53]} & 31.7 & 87.1 {\scriptsize[85,89]} & 70.8 & 78.1 {\scriptsize[72,84]} & 66.3 \\
\bottomrule
\end{tabular}}
\end{table*}

\Cref{tab:main} gives strict IDF1 on the five benchmarks; the complete metrics are in \cref{tab:full} of the
supplement.
On the three edited datasets PHALP++ is the best non-oracle method by a wide margin, and on TBBT and \emph{Hannah} it also
exceeds the SAM~3 oracle, which is told every identity but has to keep it on its own.
The learned memory reader contributes most where identities return often (TBBT and Titanic); on \emph{Hannah} the hand-set rule
alone is already close.
On PoseTrack21, where sequences are short and continuous, PHALP++ remains the best non-oracle method, so the identity machinery
does not harm ordinary tracking.
HOTA gives the same ranking.
PHALP++ reaches 55.5 on TBBT, 62.4 on \emph{Hannah} and 30.2 on Titanic, against at most 25.0, 48.5 and 19.4 for
the end-to-end trackers; it is above the SAM~3 oracle on the first two (41.0 and 44.3) and just below it on Titanic
(31.7), and on PoseTrack21 it leads with 62.3 against 61.4 for the next non-oracle method.
On Titanic the strict protocol is much harsher than HOTA on trackers that do not link identities across shots: a track is
scored only once it covers 5 labelled frames, and MovieNet labels only a few keyframes per shot, so PHALP keeps 2.4 strict IDF1
but 17.2 HOTA (PHALP++: 36.1 and 30.2).
DanceTrack is the exception: the end-to-end trackers were trained on it and lead.
\Cref{tab:full} shows why: PHALP++ is precise there but recovers only half of each identity, because the dancers look alike,
their faces are small, and PHALP's location and pose cues are not trained for synchronised motion.
Its detection accuracy is lower as well (DetA 70.3 against 76.2--76.4), since the end-to-end models were trained to detect these
dancers.
The same table separates the two failure modes on TBBT: the end-to-end trackers are reasonably precise but recover about a
quarter of each identity, because they restart identities at every cut, whereas PHALP++ is balanced in ID precision and recall.

\subsection{Identity over time}
\label{sec:results_time}

\begin{figure*}[t]
\centering
\begin{minipage}[t]{0.49\linewidth}\centering
\includegraphics[width=\linewidth]{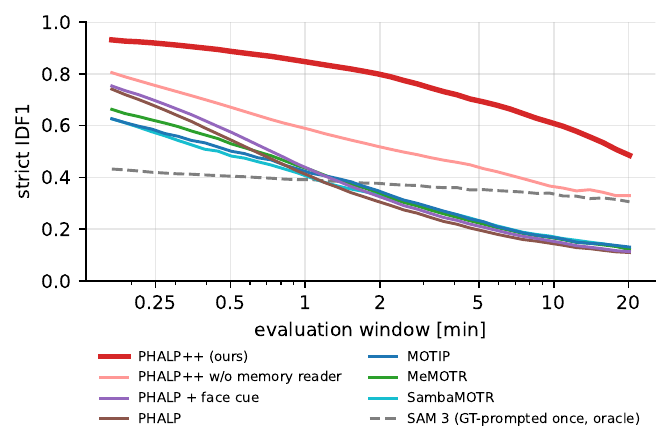}
\end{minipage}\hfill
\begin{minipage}[t]{0.49\linewidth}\centering
\includegraphics[width=\linewidth]{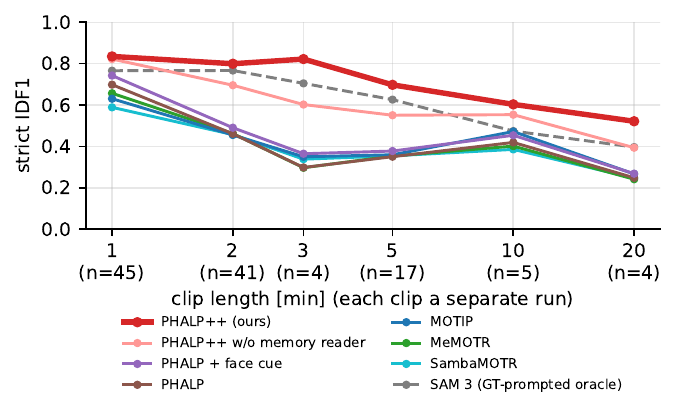}
\end{minipage}
\caption{\textbf{Identity consistency over time.}
\emph{Left:} strict IDF1 of windows cut from the runs on the two full TBBT episodes, as a function of the window length
(averaged over all window positions). SAM 3 is prompted once at the start of the episode.
\emph{Right:} strict IDF1 of separately run clips of increasing length (TBBT and \emph{Hannah}; $n$ = number of clips); here SAM 3 is
prompted anew in every clip. The numbers behind both plots are in \cref{tab:length}.}
\label{fig:time}
\end{figure*}

\Cref{fig:time} measures how long identities stay consistent.
On the left, the output of each tracker on a full TBBT episode is cut into windows of a given length at every position, and each
window is scored on its own.
PHALP++ keeps most of its strict IDF1 up to five-minute windows and about half over the whole 20-minute episode, whereas PHALP and
the end-to-end trackers fall to roughly a tenth within ten minutes.
On the right, separately run clips of increasing length show the same ordering at every length from 1 to 20 minutes, and PHALP++
leads the per-clip-prompted SAM~3 oracle from five minutes on.

\paragraph{SAM 3 depends on its prompts.}
The two plots disagree about SAM~3.
Prompted once at the start of an episode, it is near-perfect in the first minute, but within a few minutes several of its objects
converge onto the same people and its ID precision collapses; prompted afresh in every clip, it is strong at every clip length.
On the 32 TBBT frame ranges that exist both as separate clips and inside the episode-long runs, its strict IDF1 halves between
the two settings, whereas PHALP++, which needs no prompt, changes little (\cref{sec:supp_sam3}).
The oracle numbers in \cref{tab:main} therefore use a ground-truth prompt at the start of every clip.

Titanic is the hardest setting: a large cast, costume changes, crowds and few labeled frames.
PHALP++ is the best non-oracle method at every clip length. Its strict IDF1 halves from 5-minute to 30-minute clips, while
the oracle, which is told every identity, degrades much less (\cref{tab:length}).

\begin{table}[t]
\centering
\caption{Strict IDF1 and HOTA (\%) on the longest clips of the edited benchmarks, mean over clips: the two full TBBT episodes
(about 20\,min), the two 20-minute \emph{Hannah} windows and the three 30-minute Titanic clips (no intervals with two or three
clips). HOTA as in \cref{tab:main}. Best non-oracle method in bold. Every clip length is in \cref{tab:length} of the supplement.}
\label{tab:long}
\small
\setlength{\tabcolsep}{4pt}
\resizebox{\linewidth}{!}{%
\begin{tabular}{@{}l c c c c c c@{}}
\toprule
& \multicolumn{2}{c}{TBBT, 20\,min} & \multicolumn{2}{c}{Hannah, 20\,min} & \multicolumn{2}{c}{Titanic, 30\,min} \\
\cmidrule(lr){2-3}\cmidrule(lr){4-5}\cmidrule(l){6-7}
Method & IDF1 & HOTA & IDF1 & HOTA & IDF1 & HOTA \\
\midrule
PHALP++ (ours) & \textbf{48.9} & \textbf{40.9} & \textbf{55.3} & \textbf{49.6} & \textbf{22.0} & \textbf{20.7} \\
PHALP++ w/o reader & 33.1 & 29.1 & 45.6 & 38.2 & 17.6 & 19.2 \\
PHALP + face cue & 11.5 & 15.2 & 42.1 & 41.3 & 3.3 & 12.2 \\
PHALP & 11.2 & 15.1 & 38.5 & 39.1 & 0.0 & 11.9 \\
\addlinespace[2pt]
MOTIP & 13.4 & 13.9 & 39.9 & 36.2 & 3.8 & 13.5 \\
MeMOTR & 12.4 & 13.5 & 35.9 & 35.4 & 6.0 & 11.7 \\
SambaMOTR & 12.4 & 13.4 & 36.9 & 36.2 & 7.4 & 12.4 \\
\midrule
SAM 3 (oracle) & 30.8 & 15.7 & 48.5 & 20.9 & 41.7 & 20.9 \\
\bottomrule
\end{tabular}}
\end{table}

\begin{table}[t]
\centering
\caption{Screen time (minutes) of five main characters of TBBT s01e04 recovered by naming one track per character (its largest
track). SAM~3 is the GT-prompted oracle. Best non-oracle method in bold. All eight characters, with the minutes in which each named
track follows another character, are in \cref{tab:supp_screentime}, and more names per character and \emph{Hannah} in
\cref{fig:supp_screentime} of the supplement.}
\label{tab:screentime}
\small
\setlength{\tabcolsep}{4pt}
\resizebox{\linewidth}{!}{%
\begin{tabular}{@{}l r r r r r r@{}}
\toprule
Character & Labelled & PHALP++ & w/o reader & PHALP & MOTIP & SAM~3 \\
\midrule
Sheldon & 11.3 & \textbf{5.3} & 4.0 & 0.7 & 0.8 & 3.0 \\
Leonard & 5.9 & \textbf{1.3} & 1.0 & 0.4 & 0.7 & 2.3 \\
Penny & 4.6 & \textbf{4.4} & 1.8 & 0.5 & 0.9 & 1.0 \\
Raj & 1.7 & \textbf{1.4} & 0.6 & 0.2 & 0.3 & 0.2 \\
Howard & 1.6 & \textbf{1.4} & 1.0 & 0.1 & 0.1 & 0.4 \\
\midrule
Combined & 25.2 & \textbf{13.8} & 8.5 & 2.0 & 2.8 & 6.9 \\
\bottomrule
\end{tabular}}
\end{table}

\paragraph{The longest videos.}
\Cref{tab:long} isolates the longest clips (every length is in \cref{tab:length} of the supplement).
On the 20-minute TBBT episodes PHALP++ keeps 48.9 strict IDF1 and 40.9 HOTA, about three times the end-to-end trackers (at most
13.4/13.9) and above the SAM~3 oracle (30.8/15.7); on the 20-minute \emph{Hannah} windows it leads the best end-to-end
tracker by 15 IDF1 and 13 HOTA points.
On the 30-minute Titanic clips only the oracle is ahead in IDF1 (41.7 against 22.0), and the two are level in HOTA (20.9/20.7).

\paragraph{Screen time analysis}
Long-term identity makes per-character analyses possible.
If a user names the largest track of each character, PHALP++ recovers $13.8$ of the $25.2$ minutes in which Sheldon, Leonard, Penny,
Raj and Howard are on screen in s01e04, against $2$ for PHALP, $2.8$ for MOTIP and $6.9$ for the SAM~3 oracle (\cref{tab:screentime}).
Its named tracks almost never follow someone else ($0.1$ minutes over all eight characters), whereas those of SAM~3 do for $6.0$
minutes (\cref{tab:supp_screentime}).
Over both TBBT episodes and both \emph{Hannah} windows, one name per character recovers 48.6\% and 54.0\% of the characters'
screen time with PHALP++ and five names 90.8\% and 89.4\%; all characters, see
supplement \cref{sec:supp_timeline} for more experiments.
The supplement also shows who is who over a full episode, re-identification after absences and cuts, the memory decisions by time
since last seen, and examples of successes and failures (\cref{sec:supp_timeline,sec:supp_reentry,sec:supp_qual}).

\subsection{Ablations}
\label{sec:results_ablation}

We remove one cue at a time on the 34 TBBT clips (\cref{tab:ablation} in the supplement).
The memory is what matters: without faces in the memory stage (rule, reader and young-track absorption), strict IDF1 drops from
77.8 to 45.9, and without body appearance in the memory to 69.0, while detection precision and recall barely move, so the loss is
entirely one of identity.
HOTA agrees: it falls by 16 and 3 points, entirely through association accuracy (AssA $-26$ and $-6$; DetA unchanged).
Of the intra-shot cues only location has a clear effect ($-3.7$ IDF1); removing texture, pose or nearness changes IDF1 by about a
point, within the paired bootstrap intervals.
The hand-set values are not critical either: moving each of eight hyperparameters below and above its value changes strict IDF1
by at most 2.0 points and HOTA by at most 1.0 (\cref{sec:supp_sensitivity}).

\subsection{The memory reader on held-out datasets}
\label{sec:results_reader}

To test the reader on unseen data, we retrain its recipe four times, each time holding out one dataset
(\emph{Hannah}, TBBT, CHIRLA or PersonPath22 training sequences), and score the held-out memory decisions (69{,}255 candidate pairs,
2{,}500 decisions; \cref{tab:reader} in the supplement).
The reader separates correct from wrong candidates better than the hand-set rule on each held-out dataset (pair AUC 87.5 against
81.2), and most clearly where faces are rare: on CHIRLA and PersonPath22 the rule is at chance (49.9/50.0) while the reader,
working from body appearance and context, reaches 76.2 and 93.4.
It ranks the right candidate first in 92.5\% of the decisions (rule: 84.6\%), and for re-identification after 30 seconds or more
in 88\% of the 51 decisions (rule: 73\%); at the operating point it links 87\% of returning identities (rule: 77\%) at 94\%
precision (rule: 97\%).

\paragraph{Runtime.}
On one RTX PRO 4000 GPU, PHALP++ runs at 3.0 frames/s with 3.5\,GB of GPU memory (PHALP 4.4 frames/s, end-to-end trackers
10--13, SAM~3 oracle 1.1; \cref{tab:supp_runtime}).
Its cost grows with the number of people in view, not with video length, whereas SAM~3 slows down as prompted identities
accumulate (\cref{sec:supp_runtime}).

%% file: sec/5_conclusion.tex
\section{Conclusion}
\label{sec:conclusion}

Standard multi-person trackers propagate identity through spatiotemporal continuity, and every shot boundary resets them.
PHALP++ closes this gap by equipping PHALP's 3D multi-modal framework with a face cue, a persistent identity memory, and a learned
reader that decides, within the bounds of a transparent rule, who a returning person is.
On edited TV and film footage this raises strict IDF1 by 15 to 52 points over PHALP and keeps identities consistent over minutes
where end-to-end trackers lose them within seconds; on continuous footage it does not harm tracking.
Our ablations show that the memory of faces carries most of this gain.
Feature films remain hard and identities without usable faces depend on
body appearance, which changes with clothing; voice and longer-term appearance models are natural next steps.

%% file: sec/6_acknowledgement.tex
\section*{Acknowledgements}
The authors thank Jathusan Rajasegaran for his valuable guidance during the early stages of this project. This work was supported by ONR MURI N00014-21-1-280, and a NSF Graduate Fellowship to NT.

%% file: sec/7_llm_statement.tex
\section*{LLM Usage Statement}
Large language models were used as writing and coding aids.
Claude Fable 5.1 (Anthropic) was used to improve the grammar, clarity, and
wording of text drafted by the authors throughout the paper. Claude Code
(Anthropic) was used to generate and refactor parts of the implementation,
including data processing, training and evaluation scripts, and the
plotting code used to produce the figures. All LLM-edited text,
LLM-generated code, and the resulting figures were reviewed, tested, and
corrected by the authors, who take full responsibility for the content of
the paper. LLMs were not used for the conception of the research idea, the
design of the method, the design of the experiments, the interpretation of
results, or the literature review; the experiments were run by the authors,
and all references were verified manually by the authors.

%% file: sec/X_suppl.tex
\clearpage
\setcounter{page}{1}
\maketitlesupplementary
\appendix

\section{Implementation details}
\label{sec:supp_impl}

\Cref{tab:hparams} lists every hyperparameter of the method with its value; the subsections below give the implementation
choices of \cref{sec:method} that are not needed to follow the method.

\subsection{Hyperparameters}
\label{sec:supp_hparams}

Please see \Cref{tab:hparams}. For hyperparameter sensitivity please see \cref{sec:supp_sensitivity}.

\begin{table*}[t]
\centering
\caption{Hyperparameters of PHALP++. One configuration is used for all datasets.}
\label{tab:hparams}
\small
\setlength{\tabcolsep}{6pt}
\begin{tabular}{@{}l >{\raggedright\arraybackslash}p{9.5cm} r@{}}
\toprule
Symbol & Meaning & Value \\
\midrule
\multicolumn{3}{@{}l}{\emph{Per-frame perception (\cref{sec:perception})}} \\
-- & detector score threshold; minimum box width $\times$ height (px) & 0.3; $24\times48$ \\
-- & containment suppression: box area inside a higher-scoring box & 80\% \\
-- & TransNetV2 boundary probability & 0.3 \\
$n_{\mathrm{hist}}$ & observations used by the per-track predictors & 7 \\
-- & face size factor $\sigma_{\mathrm{size}}$: 0 at / 1 at face height (px) & 20 / 60 \\
\addlinespace[2pt]
\multicolumn{3}{@{}l}{\emph{Intra-shot association (\cref{sec:face}, \crefrange{eq:cost}{eq:mface})}} \\
$\beta_T,\beta_P,\beta_L,\beta_N$ & PHALP cost weights & 4.0536, 1.3070, 0.3792, 4.1658 \\
$\beta_F$ & face factor weight & 4 \\
$q_0,\,q_1$ & quality ramp of $w(q)$ & 0.1, 0.5 \\
$C_{\max}$ & cost above which a pair is rejected & 100 \\
$n_{\mathrm{conf}}$ & matched frames before a track is confirmed & 5 \\
$\iota_{\mathrm{new}}$ & IoU with a live track above which no new track starts & 0.5 \\
\addlinespace[2pt]
\multicolumn{3}{@{}l}{\emph{Identity memory (\cref{sec:memory}, \cref{eq:banks})}} \\
$K_F,\,K_A$ & face bank / appearance bank size & 30, 20 \\
$q_F$ & minimum face quality to enter $\mathcal{F}_i$ & 0.1 \\
$\delta_{\mathrm{dup}}$ & cosine above which two faces merge & 0.9 \\
$\delta_x,\,s_x$ & exclusive admission: margin, similarity floor & 0.15, 0.35 \\
$\iota_A$ & IoU with another detection above which no appearance is stored & 0.6 \\
$T_{\mathrm{lost}}$ & frames unseen before deletion / retirement & 200 \\
$R_{\max}$ & retired gallery size & 500 \\
\addlinespace[2pt]
\multicolumn{3}{@{}l}{\emph{Memory decisions (\cref{sec:decisions}, \cref{eq:admissible,eq:absorb,eq:link})}} \\
$\tau_f^{b},\,\tau_f^{r}$ & face threshold at a boundary / at re-identification & 0.30, 0.40 \\
$q_{\min}^{b},\,q_{\min}^{r}$ & usable-face quality at a boundary / at re-identification & 0.10, 0.20 \\
$\tau_a$ & appearance threshold (boundary, no usable face) & 0.50 \\
$\tau_p$ & reader probability to accept a link & 0.30 \\
$T_{\mathrm{young}},\,\tau_y$ & young-track absorption: window (frames), threshold & 30, 0.45 \\
\addlinespace[2pt]
\multicolumn{3}{@{}l}{\emph{Memory reader (\cref{sec:reader}, \cref{sec:supp_reader})}} \\
-- & token width; encoder layers; heads; feed-forward width; dropout & 64; 2; 4; 128; 0.1 \\
-- & PCA dimension of appearance embeddings & 96 \\
-- & AdamW: learning rate (one-cycle); weight decay; batch size (decisions); epochs & $2{\cdot}10^{-3}$; $10^{-4}$; 96; 12 \\
\bottomrule
\end{tabular}
\end{table*}

\subsection{Detection and shot boundaries}
\label{sec:supp_detection}

People are detected with YOLO11x-seg (COCO weights, person class, input size 1024, score $\geq 0.3$, full-resolution instance
masks).
Because a partially visible person is often detected twice (whole body and torso), a box is suppressed when at least 80\% of its
area lies inside a higher-scoring box (containment suppression).
Boxes narrower than 24 or shorter than 48 pixels are discarded; PHALP's original limit ($50\times100$) removed most people in wide
shots.
Each track's predictors use its last $n_{\mathrm{hist}}=7$ observations.
Shot boundaries are detected with TransNetV2 (boundary probability $>0.3$), which runs once over the video before tracking starts,
so each frame's boundary decision uses up to 74 future frames; everything else in the tracker is causal
(\cref{sec:supp_causal}).

\subsection{Face detection, assignment and quality}
\label{sec:supp_faces}

Faces are detected with SCRFD-10G (InsightFace antelopev2), aligned to $112\times112$ from the five landmarks, and embedded with
AdaFace IR-101 trained on WebFace12M.
A face is assigned to a body only if its centre lies inside the body box and within the top 45\% of its height, its height is between
6\% and 60\% of the body height, and at least 30\% of the face box is covered by the person mask; each body receives at most one
face and each face at most one body.
In the quality of \cref{eq:quality}, the size factor $\sigma_{\mathrm{size}}$ rises linearly from 0 at a 20-pixel to 1 at a
60-pixel face, and the frontality factor $\sigma_{\mathrm{frontal}}$ is computed from the horizontal offset of the nose between
the eyes.
The CLIP-ReID embedding is the class token concatenated with its projection (1280 dimensions).

\subsection{Intra-shot track management}
\label{sec:supp_tracks}

Pairs with cost $C>C_{\max}$ (\cref{eq:cost}) are rejected before Hungarian matching.
When a track's face bank is empty, the face factor of \cref{eq:mface} falls back to the track's most recent face.
New tracks are tentative until matched in $n_{\mathrm{conf}}$ frames and are deleted after $T_{\mathrm{lost}}$ frames without
a match.
To prevent duplicate identities, an unmatched detection does not start a track if it overlaps the last box of a live track seen
within the last 30 frames with IoU $\geq\iota_{\mathrm{new}}$.

\subsection{Memory decision rule}
\label{sec:supp_rule}

A face is \emph{usable} for \cref{eq:admissible} if $q_j\geq q_{\min}^{b}$ at a boundary and $q_j\geq q_{\min}^{r}$ at
re-identification.
Appearance similarities in the rule and in the reader are cosines between the CLIP-ReID embeddings after projection to 96
dimensions with a PCA fitted on the training sequences (84.6\% of the variance).
On a boundary frame, re-identification of the detections that remain unmatched consults only the retired gallery, since all tracks
were already considered in the boundary matching.

\section{Memory reader details}
\label{sec:supp_reader}

\paragraph{Inputs.}
Each stored face gives a token of 7 values: cosine to the detection's face, the entry's quality, the detection's face quality, the
entry's age, the ratio of the two face sizes, whether both were seen in the same shot, and whether the detection has a face.
Each stored appearance embedding gives a token of 3 values: cosine to the detection, age, and same shot.
The state token has 16 values: track length, time since last seen, boundary flag, same shot, overlap, distance and height ratio
between the last box and the detection, depth ratio, detection confidence and face quality, fill of the two banks, face size and
frontality, and whether a face is present.

\paragraph{Architecture.}
Each token type is projected to 64 dimensions by its own two-layer MLP and receives a type embedding; a learned summary token is
prepended, and two pre-norm Transformer encoder layers (4 heads, feed-forward width 128, dropout 0.1) attend over at most 52 tokens.
An MLP on the summary token gives the logit of the pair; a linear head on four detection features (face quality, face present,
boundary flag, detection confidence) gives the ``new person'' logit.

\paragraph{Training data.}
Every tracked box is labelled with a ground-truth identity when exactly one labelled person matches it; a tracker id is labelled by
the majority identity of its boxes.
Two augmentations add decisions: every within-shot decision is duplicated as a boundary decision with the spatial and same-shot
inputs neutralised, and for every identity eight segments of 5--60\,s are cut out of its observations, so that the following
observation becomes a re-identification after a long gap.
Only 25\% of the short within-shot continuations of the ground-truth keying are kept, so that decisions the memory actually faces
dominate.
In total the training set has 75{,}644 decisions with 1.23\,M candidate pairs under the ground-truth keying and 43{,}811 decisions
with 1.31\,M pairs under the tracker keying, including the long-gap decisions but not the boundary duplicates; the gaps cut out
are 5--60\,s long.

\paragraph{Optimisation.}
Candidates of unknown identity are masked from the loss.
We train with AdamW (learning rate $2\cdot10^{-3}$ with a one-cycle schedule, weight decay $10^{-4}$, batches of 96 decisions,
12 epochs) on the training and validation splits together; the acceptance probability $\tau_p$ had been chosen on the validation
split with a reader trained on the training split alone.

\section{Association cost details}
\label{sec:supp_modalities}

We give the terms of \cref{eq:cost}; they follow PHALP~\cite{rajasegaran2021trackingpeoplepredicting3d}.

\paragraph{Texture.}
HMAR's texture autoencoder encodes the visible part of the track's predicted UV texture map and of the detection's map (both masked
to the surface visible in both) into embeddings $\mathbf{e}_i,\mathbf{e}_j$, and
$d_{\mathrm{tex}}(i,j) = 100\,\lVert \mathbf{e}_i/10^{3} - \mathbf{e}_j/10^{3}\rVert_2^2$.
The track's texture map is a running average of its observations, weighted by detection confidence.

\paragraph{Pose.}
$d_{\mathrm{pose}}$ is the squared Euclidean distance between the SMPL parameter vectors (global orientation, body pose and shape)
of the track's prediction and the detection, clamped at 1.5 in \cref{eq:cost}.
The prediction comes from PHALP's pose transformer over the track's last 7 observations.

\paragraph{Location and nearness.}
For every track, independent ridge regressions over its last 7 observations extrapolate the root joint's image coordinates and the
logarithm of its depth $z$ to the current frame (at most 48 frames ahead); their prediction intervals give the uncertainties
$c_{xy}$ and $c_n$, which widen the tolerance of \cref{eq:cost} for tracks whose motion is uncertain.
$d_{xy}$ is the image distance between the predicted and the detected root joint and $|\log(z_i/z_j)|$ the relative change of
depth.
At a shot boundary the location history of a matched track is reset to the new detection.

\paragraph{Weights.}
$\beta_T=4.0536$, $\beta_P=1.3070$, $\beta_L=0.3792$, $\beta_N=4.1658$, and the face factor uses $\beta_F=4$ with the
quality weight and clamp of \cref{eq:mface}.
In the ablations of \cref{tab:ablation}, a cue is removed by making its factor constant
($\beta_T=0$, $\beta_P=0$, or $\beta_L,\beta_N\to\infty$).

\section{Online behaviour}
\label{sec:supp_causal}

PHALP++ processes frames in order and keeps no future information in its state, with two exceptions that we state explicitly.
TransNetV2 runs over the whole video before tracking starts, and its decision for a frame depends on up to 74 future frames.
The output of a frame can be revised after it was produced: when a track is confirmed (after 5 matches) its first 4 frames are
written retroactively, as in PHALP, and when a young track is absorbed into an earlier identity its frames are relabelled, at most
30 frames back.
No other smoothing or post-processing is applied.

\section{Benchmarks and evaluation protocol}
\label{sec:supp_benchmarks}

Please see benchmark statistics in \cref{tab:datasets} and \cref{tab:cliplengths}

\subsection{Benchmarks}

\begin{table}[t]
\centering
\caption{Benchmarks. Minutes at the source frame rate; boxes are labelled person boxes.}
\label{tab:datasets}
\footnotesize
\setlength{\tabcolsep}{3pt}
\begin{tabular}{@{}l r r r >{\raggedright\arraybackslash}p{2.9cm}@{}}
\toprule
Benchmark & Clips & Duration & Boxes & Labels \\
\midrule
TBBT        & 34  & 133\,min & 330k & named characters, every frame \\
Hannah      & 83  & 223\,min & 505k & named characters, every frame \\
Titanic     & 80  & 371\,min & 4.3k & cast, keyframes only \\
PoseTrack21 & 170 & 20k frames & 136k & everyone (with ignore regions) \\
DanceTrack  & 25  & 21\,min  & 225k & everyone \\
\bottomrule
\end{tabular}

\vspace{8pt}
\caption{Clip lengths: number of clips per nominal length. Every clip is within half a minute of its column, except one Titanic
10-minute clip of 5.4\,min; the 20-minute TBBT clips are the two full episodes (20.2 and 20.5\,min).}
\label{tab:cliplengths}
\footnotesize
\setlength{\tabcolsep}{4pt}
\begin{tabular}{@{}l r r r r r r r@{}}
\toprule
& \multicolumn{7}{c}{Clip length (min)} \\
\cmidrule(l){2-8}
Benchmark & 1 & 2 & 3 & 5 & 10 & 20 & 30 \\
\midrule
TBBT    & -- & 20 & 4  & 8  & -- & 2  & -- \\
Hannah  & 46 & 21 & -- & 9  & 5  & 2  & -- \\
Titanic & 37 & -- & -- & 30 & 10 & -- & 3  \\
\addlinespace[2pt]
PoseTrack21 & \multicolumn{7}{l}{170 sequences of 58--151 frames (median 119)} \\
DanceTrack  & \multicolumn{7}{l}{25 sequences of 9\,s to 2\,min (median 50\,s)} \\
\bottomrule
\end{tabular}
\end{table}

\paragraph{TBBT.}
34 clips from two episodes of \emph{The Big Bang Theory} (season~1, episodes~4 and~6), 190{,}911 frames (133\,min) at
23.976\,frames/s and $1138\times640$ pixels.
Each episode contributes the full episode (20.2 and 20.5\,min), ten 2-minute and four 5-minute windows that tile it, and two 3-minute
clips.
Labels are the body boxes of the named characters from VPCD~\cite{brown2021facebodyvoicevideo}, including back views; extras are
labelled only where VPCD labels them.
VPCD was annotated on a different release of the episodes, so we rescale its boxes to our video and align them by matching shot
cuts, and keep one box per frame and character.
93\% of the frames (178{,}024) carry at least one label, with 330k boxes in total.
At about 9\% of the cuts the labelled boxes switch 1--8 frames away from the cut (\cref{fig:supp_timeline}).

\paragraph{Hannah.}
83 clips from the film \emph{Hannah and Her Sisters}, 320{,}943 frames (223\,min) at 23.976\,frames/s: 41 one-minute, 20 two-minute,
eight 5-minute, four 10-minute and two 20-minute windows from the first 40 minutes of the film, and eight clips of 1 to 10 minutes
centred on individual characters.
The annotations of~\cite{ozerov2013hannah} mark the face and upper body of the named characters (505k boxes on 238{,}812 frames,
74\% of the frames); where a character has two boxes in a frame, the larger is kept.
As these are not full-body boxes, a predicted body box matches a label if it contains at least half of it (intersection over the
labelled box's area $\geq 0.5$), both for strict IDF1 and, in place of IoU, for HOTA.
One 1-minute window has no labelled box and is left out of all means.

\paragraph{Titanic.}
80 clips cut from the film \emph{Titanic} ($3\times30$, $10\times10$, $30\times5$ and $37\times1$ minutes; 534k frames, 371\,min),
labelled with the cast boxes of MovieNet~\cite{huang2020movienetholisticdatasetmovie}.
MovieNet labels the cast only on a few keyframes per shot: the 80 clips have 3{,}302 labelled frames with 4.3k boxes, so a clip
with few labels yields a noisy IDF1.
Only the labelled keyframes are scored.
The main paper reports the mean over the 29 clips with at least 50 labelled boxes; \cref{sec:supp_titanic} gives the mean over all
80 clips and the pooled score, under which PHALP++ is also the best non-oracle method.

\paragraph{PoseTrack21.}
The 170 validation sequences of the PoseTrack21 tracking task~\cite{doering2022posetrack21}: short, continuous and crowded, with
20{,}161 annotated frames and 136k boxes of 1{,}878 identities.
Everyone is labelled except the people inside ignore regions; the regions are stored as their bounding boxes and passed to
TrackEval as distractors, so predictions on them are not counted.
The reader's training data contain PoseTrack18 training sequences only, which are disjoint from these.

\paragraph{DanceTrack.}
The 25 validation sequences of DanceTrack~\cite{sun2022dancetrack}: 25{,}508 frames (21\,min) at 20\,frames/s, every frame labelled,
225k boxes of 273 identities.
The sequences are at most 2 minutes long and contain no shot cuts; the dancers look alike and cross frequently, and the
end-to-end trackers were trained on the training split of this dataset.

\paragraph{Training data of the memory reader.}
The memory reader is trained on 348 sequences from ten datasets: other parts of \emph{Hannah and Her Sisters}, TBBT episodes 1--3,
PoseTrack18, DanceTrack and SportsMOT training sequences, the first halves of MOT17 and MOT20, PersonPath22, CHIRLA and AVA.
No training sequence shares frames with a benchmark clip.
The \emph{Hannah} and TBBT training clips show the same actors as the benchmarks, but the reader sees only similarities, never
embeddings, and we also evaluate it on held-out datasets (\cref{sec:results_reader}).
How the training decisions are built from these sequences is described in \cref{sec:supp_reader}.

\subsection{Metrics}
\label{sec:supp_protocol}

\paragraph{Why a strict protocol.}
TBBT, \emph{Hannah} and Titanic label only the named characters (Titanic only on keyframes).
Standard metrics~\cite{ristani2016performance} treat every predicted box without a label as a false positive, so on these videos
they would mostly measure how many unlabelled people a tracker follows, and not whether it keeps the identities of the labelled
ones: a tracker that correctly follows every extra in a scene is penalised for each of them, and one that tracks fewer people is
rewarded.
On TBBT, for example, the precision of PHALP++ without any filter is 65.8\%, against 96.4\% under the strict protocol; the
difference is mostly boxes that the labels do not cover, and it is the same for PHALP (65.3\%), which uses the same detector.
The labels can only tell us whether a labelled character keeps their identity, and the strict protocol restricts the score to
that question.

\paragraph{Strict IDF1.}
Each predicted track is assigned to the labelled identity it covers most often (at least 5
matched frames, and at least twice as many as the runner-up), and its boxes are scored only on frames where that identity is
labelled; unassigned tracks are discarded.
Tracks keep their own IDs, so a character who is split over several tracks, or whose track changes, still loses IDF1, and a track
that mixes several characters without a clear majority is discarded and counts as a miss for all of them.
What the protocol removes is only the penalty for boxes that the labels cannot judge.
We apply the same protocol to every dataset and every method, and report MOTA, ID precision (IDP), ID recall (IDR), the number
of ID switches (IDs) and precision and recall under it.
These three numbers describe the assigned tracks only and differ from their standard definitions.
Because an unassigned track is discarded with all its boxes, a labelled person counts as found only when the box on them belongs to
a track assigned to them, so recall under the strict protocol is lower than a tracker's detection recall: on TBBT, MOTIP has a
strict recall of 41.4\% although its boxes cover 89.3\% of the labelled boxes when all predictions are kept (PHALP++: 94.9\% and
97.3\%).
For the same reason ID switches are counted only among the assigned tracks, and a tracker whose tracks are mostly discarded
shows few of them: without the filter MOTIP has 4{,}724 switches on TBBT instead of 1{,}125, and PHALP++ 1{,}157 instead of 799.
ID switches should therefore be compared only between methods of similar recall and read together with IDR.
We do not report precision without the filter on TBBT, \emph{Hannah} and Titanic, where every tracked person other than the labelled
characters would count as a false positive.
We also report HOTA, DetA and AssA~\cite{luiten2021hota}, computed with the official TrackEval code on all predictions, without
the strict filter; on TBBT, \emph{Hannah} and Titanic, tracked people other than the labelled characters therefore count as false
positives for every method.
Two benchmarks need an adaptation: on \emph{Hannah}, whose labels are face and upper-body boxes, TrackEval's IoU is replaced by the
matching criterion of strict IDF1 (the fraction of the labelled box inside the predicted box), and on Titanic only the labelled
keyframes are scored.
All numbers are means over clips; brackets give 95\% bootstrap intervals over clips (2{,}000 resamples), and every method is scored
on the same clips.
Boxes are matched at IoU $\geq 0.5$ on TBBT, Titanic, PoseTrack21 and DanceTrack, and with the containment criterion above on
\emph{Hannah}.

\subsection{Compared methods}
\label{sec:supp_methods}

\emph{PHALP}~\cite{rajasegaran2021trackingpeoplepredicting3d} is the original tracker with our detector and minimum box size.
\emph{PHALP + face cue} adds the face factor of \cref{eq:mface}, computed against the track's most recent face, without
memory, shot handling or re-identification.
\emph{PHALP++ w/o memory reader} is the full system with the memory decisions taken by the hand-set rule alone.
In this variant the appearance test of the rule compares the raw CLIP-ReID embeddings with a threshold of 0.86, instead of the
PCA-projected embeddings with $\tau_a=0.50$, and is also applied at re-identification.
MOTIP~\cite{gao2025motip}, MeMOTR~\cite{gao2024memotrlongtermmemoryaugmentedtransformer} and SambaMOTR~\cite{segu2025samba} are
recent end-to-end trackers with long-term or state-space memory; we use the authors' released DanceTrack models, as DanceTrack is
the dataset these methods are developed on.
\emph{SAM 3}~\cite{carion2026sam3segmentconcepts} is not a fair competitor but an oracle: every identity is prompted with its
ground-truth box when it first appears, so it never has to detect people or decide who is new; it is never re-prompted.

\section{SAM 3: fresh prompts versus one long run}
\label{sec:supp_sam3}

\begin{figure}[t]
\centering
\includegraphics[width=\linewidth]{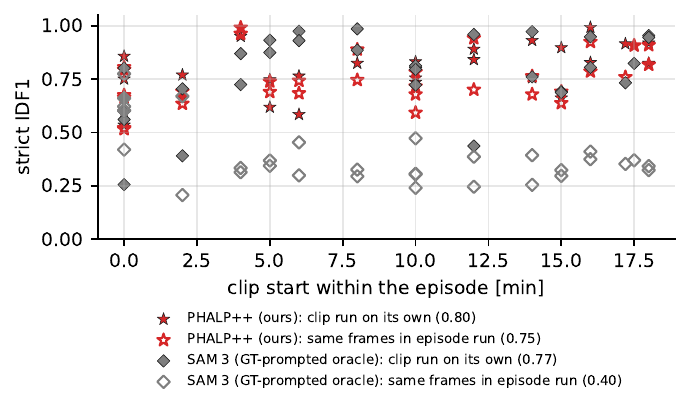}
\caption{Strict IDF1 of the 32 TBBT frame ranges that exist both as separate clips and inside the full-episode runs, against the
start of the range within its episode. Filled markers: the range run as its own clip (SAM 3 is prompted at the start of the clip);
open markers: the same frames cut from the episode-long run (SAM 3 was prompted once at the start of the episode). Means in the legend.}
\label{fig:supp_reprompt}
\end{figure}

\Cref{fig:supp_reprompt} explains the difference between SAM~3's results in \cref{tab:main} and in
\cref{fig:time} (left).
On ranges at the very start of an episode the two numbers are identical, which confirms that the windows of the long run are
scored correctly.
Later in the episode, the separately run clips give SAM~3 a fresh ground-truth prompt for every identity, while in the
episode-long run several objects have converged onto the same people and output identical boxes, which lowers ID precision.
PHALP++ uses no prompt, and its two numbers stay close.

\section{Complete results per benchmark}
\label{sec:supp_full}

Please see the complete results in \cref{tab:full}

\begin{table*}[p]
\centering
\small
\caption{Complete results, one block per benchmark. MOTA to recall follow the strict protocol; HOTA, DetA and AssA are
computed with the official TrackEval code on all predictions (\emph{Hannah}: IoB criterion of strict IDF1; Titanic: labelled
keyframes only; \cref{sec:results}). All numbers are means over clips (\%), except ID switches (IDs), which are summed over clips; brackets after IDF1 give 95\% bootstrap intervals over clips. Best non-oracle
method per column in bold. ID switches, precision and recall are counted on the assigned tracks only and are comparable only
between methods of similar recall (\cref{sec:supp_protocol}). On \emph{Titanic}, PHALP and PHALP + face cue have almost no ID switches only because they keep
almost no identity long enough to be assigned (IDR 1.2--1.3).}
\label{tab:full}
\setlength{\tabcolsep}{5pt}
\resizebox*{!}{0.84\textheight}{%
\begin{tabular}{@{}l r l r r r r r r r r@{}}
\toprule
& \multicolumn{7}{c}{Strict protocol} & \multicolumn{3}{c}{TrackEval, all predictions} \\
\cmidrule(lr){2-8}\cmidrule(l){9-11}
Method & MOTA$\uparrow$ & \multicolumn{1}{c}{IDF1$\uparrow$} & IDP$\uparrow$ & IDR$\uparrow$ & IDs$\downarrow$ & Prec.$\uparrow$ & Rec.$\uparrow$ & HOTA$\uparrow$ & DetA$\uparrow$ & AssA$\uparrow$ \\
\midrule
\multicolumn{11}{@{}l}{\textbf{\emph{The Big Bang Theory}} \quad 34 clips} \\
\cmidrule(r){1-1}\cmidrule(lr){2-11}
PHALP++ (ours) & \textbf{91.2} & \textbf{77.8} {\scriptsize[73, 82]} & \textbf{78.4} & \textbf{77.2} & \textbf{799} & \textbf{96.4} & \textbf{94.9} & \textbf{55.5} & \textbf{57.5} & \textbf{54.5} \\
PHALP++ w/o memory reader & 79.1 & 56.8 {\scriptsize[51, 62]} & 57.2 & 56.6 & 1883 & 90.4 & 89.7 & 45.1 & 56.8 & 36.9 \\
PHALP + face cue & 77.4 & 29.6 {\scriptsize[26, 34]} & 31.2 & 28.4 & 2502 & 93.6 & 84.0 & 28.6 & 55.8 & 16.0 \\
PHALP & 78.8 & 26.3 {\scriptsize[23, 30]} & 27.3 & 25.6 & 3084 & 93.2 & 86.2 & 27.4 & 57.1 & 14.1 \\
\addlinespace[2pt]
MOTIP & 30.3 & 30.1 {\scriptsize[25, 35]} & 44.7 & 23.5 & 1125 & 79.6 & 41.4 & 24.2 & 44.0 & 14.2 \\
MeMOTR & 43.1 & 29.9 {\scriptsize[26, 35]} & 39.1 & 25.0 & 1232 & 85.7 & 53.3 & 23.8 & 44.1 & 13.9 \\
SambaMOTR & 35.7 & 30.9 {\scriptsize[26, 36]} & 47.5 & 23.8 & 817 & 86.7 & 42.7 & 25.0 & 47.6 & 14.2 \\
\addlinespace[2pt]
SAM 3, GT-prompted (oracle) & 52.6 & 74.1 {\scriptsize[67, 81]} & 75.7 & 74.9 & 311 & 78.3 & 77.8 & 41.0 & 37.4 & 45.7 \\
\addlinespace[3pt]\midrule
\multicolumn{11}{@{}l}{\textbf{\emph{Hannah and Her Sisters}} \quad 83 clips} \\
\cmidrule(r){1-1}\cmidrule(lr){2-11}
PHALP++ (ours) & \textbf{89.4} & \textbf{78.2} {\scriptsize[75, 81]} & 79.8 & \textbf{76.9} & 2321 & \textbf{96.8} & \textbf{93.2} & \textbf{62.4} & \textbf{63.4} & \textbf{62.9} \\
PHALP++ w/o memory reader & 74.5 & 76.0 {\scriptsize[72, 80]} & \textbf{83.0} & 71.8 & 1270 & 93.7 & 80.4 & 58.2 & 62.8 & 56.3 \\
PHALP + face cue & 84.9 & 66.6 {\scriptsize[63, 70]} & 69.8 & 64.2 & 1962 & 96.5 & 88.8 & 55.3 & 63.2 & 50.2 \\
PHALP & 85.6 & 62.9 {\scriptsize[59, 67]} & 65.0 & 61.3 & 3615 & 96.0 & 90.5 & 53.3 & 63.0 & 47.3 \\
\addlinespace[2pt]
MOTIP & 58.2 & 58.2 {\scriptsize[54, 63]} & 71.5 & 51.4 & 1630 & 90.6 & 65.2 & 46.5 & 55.5 & 41.0 \\
MeMOTR & 72.1 & 59.1 {\scriptsize[56, 63]} & 67.9 & 53.5 & 1389 & 95.7 & 75.8 & 48.5 & 58.2 & 42.4 \\
SambaMOTR & 57.5 & 54.9 {\scriptsize[51, 59]} & 72.7 & 46.4 & \textbf{851} & 95.4 & 60.6 & 46.9 & 57.2 & 41.0 \\
\addlinespace[2pt]
SAM 3, GT-prompted (oracle) & 49.8 & 70.8 {\scriptsize[66, 75]} & 76.6 & 68.1 & 371 & 78.6 & 70.0 & 44.3 & 40.4 & 49.6 \\
\addlinespace[3pt]\midrule
\multicolumn{11}{@{}l}{\textbf{\emph{Titanic}} \quad 29 clips with $\geq$50 labelled boxes} \\
\cmidrule(r){1-1}\cmidrule(lr){2-11}
PHALP++ (ours) & \textbf{33.8} & \textbf{36.1} {\scriptsize[30, 42]} & 68.3 & \textbf{27.2} & 150 & 92.7 & \textbf{40.5} & \textbf{30.2} & 45.5 & \textbf{20.9} \\
PHALP++ w/o memory reader & 18.1 & 27.4 {\scriptsize[23, 32]} & 59.3 & 19.9 & 531 & 88.5 & 34.9 & 25.6 & 45.9 & 14.7 \\
PHALP + face cue & 1.4 & 2.1 {\scriptsize[1, 5]} & \textbf{90.5} & 1.2 & \textbf{1} & \textbf{95.7} & 1.5 & 17.3 & 43.3 & 7.6 \\
PHALP & 1.5 & 2.4 {\scriptsize[1, 5]} & 84.1 & 1.3 & \textbf{1} & 93.2 & 1.6 & 17.2 & \textbf{46.2} & 7.1 \\
\addlinespace[2pt]
MOTIP & 4.1 & 6.1 {\scriptsize[3, 10]} & 64.8 & 3.8 & 15 & 84.1 & 5.9 & 19.4 & 41.0 & 9.7 \\
MeMOTR & 7.6 & 10.8 {\scriptsize[7, 16]} & 76.2 & 6.6 & 16 & 93.6 & 8.8 & 17.4 & 36.6 & 9.0 \\
SambaMOTR & 7.8 & 12.1 {\scriptsize[8, 17]} & 69.6 & 7.3 & 29 & 90.7 & 9.7 & 18.9 & 38.3 & 9.9 \\
\addlinespace[2pt]
SAM 3, GT-prompted (oracle) & 20.3 & 43.1 {\scriptsize[33, 53]} & 65.4 & 38.9 & 83 & 70.8 & 41.5 & 31.7 & 33.8 & 30.4 \\
\addlinespace[3pt]\midrule
\multicolumn{11}{@{}l}{\textbf{PoseTrack21 (val)} \quad 170 clips} \\
\cmidrule(r){1-1}\cmidrule(lr){2-11}
PHALP++ (ours) & 62.3 & \textbf{72.4} {\scriptsize[69, 76]} & 90.2 & \textbf{64.2} & 398 & 93.6 & \textbf{66.7} & \textbf{62.3} & 57.2 & \textbf{70.6} \\
PHALP++ w/o memory reader & 58.3 & 69.2 {\scriptsize[66, 73]} & 89.3 & 60.8 & 370 & 92.6 & 63.0 & 61.3 & \textbf{57.8} & 67.9 \\
PHALP + face cue & 61.9 & 70.8 {\scriptsize[67, 74]} & 89.3 & 62.6 & 447 & 94.1 & 66.1 & 61.4 & 56.9 & 69.0 \\
PHALP & \textbf{62.4} & 69.6 {\scriptsize[66, 73]} & 87.3 & 61.6 & 667 & \textbf{94.2} & 66.6 & 60.5 & 57.2 & 66.8 \\
\addlinespace[2pt]
MOTIP & 53.6 & 65.7 {\scriptsize[62, 70]} & 86.9 & 58.1 & 544 & 90.4 & 60.2 & 56.8 & 54.6 & 61.3 \\
MeMOTR & 59.4 & 69.4 {\scriptsize[66, 73]} & \textbf{91.2} & 60.7 & \textbf{198} & 94.2 & 62.6 & 58.9 & 53.9 & 66.5 \\
SambaMOTR & 55.1 & 66.6 {\scriptsize[63, 70]} & 90.4 & 57.8 & 226 & 93.0 & 59.3 & 57.9 & 53.8 & 64.7 \\
\addlinespace[2pt]
SAM 3, GT-prompted (oracle) & 77.0 & 87.1 {\scriptsize[85, 89]} & 90.4 & 84.9 & 94 & 90.7 & 85.1 & 70.8 & 66.1 & 77.6 \\
\addlinespace[3pt]\midrule
\multicolumn{11}{@{}l}{\textbf{DanceTrack (val)} \quad 25 clips} \\
\cmidrule(r){1-1}\cmidrule(lr){2-11}
PHALP++ (ours) & 60.1 & 59.6 {\scriptsize[53, 66]} & 76.1 & 50.8 & 1212 & 96.2 & 63.0 & 55.1 & 70.3 & 44.7 \\
PHALP++ w/o memory reader & 50.5 & 51.5 {\scriptsize[44, 59]} & 72.2 & 41.8 & 1042 & 94.8 & 53.5 & 49.8 & 70.0 & 36.6 \\
PHALP + face cue & 56.2 & 55.6 {\scriptsize[50, 61]} & 74.4 & 45.8 & 1125 & 96.1 & 58.9 & 51.8 & 70.0 & 39.6 \\
PHALP & 56.2 & 48.6 {\scriptsize[43, 54]} & 64.8 & 39.8 & 1463 & 95.8 & 59.1 & 46.5 & 70.0 & 32.3 \\
\addlinespace[2pt]
MOTIP & 69.7 & \textbf{72.1} {\scriptsize[65, 79]} & \textbf{85.0} & \textbf{65.1} & 766 & 96.5 & 72.4 & \textbf{65.3} & 76.2 & \textbf{57.7} \\
MeMOTR & \textbf{72.2} & 70.8 {\scriptsize[64, 78]} & 82.8 & 63.8 & \textbf{665} & \textbf{97.5} & \textbf{74.2} & 64.9 & \textbf{76.4} & 56.5 \\
SambaMOTR & 66.8 & 67.9 {\scriptsize[60, 76]} & 82.7 & 59.6 & 692 & 97.3 & 68.6 & 63.0 & 76.2 & 53.6 \\
\addlinespace[2pt]
SAM 3, GT-prompted (oracle) & 64.0 & 78.1 {\scriptsize[72, 84]} & 82.9 & 74.7 & 517 & 85.6 & 76.7 & 66.3 & 63.2 & 70.0 \\
\bottomrule
\end{tabular}}
\end{table*}

\section{Ablations}
\label{sec:supp_ablation}

\begin{table*}[t]
\centering
\small
\caption{Ablation on the 34 TBBT clips: the full system and the system with one cue removed, under the strict protocol and
with TrackEval on all predictions. Means over clips (\%); ID switches summed over clips.}
\label{tab:ablation}
\setlength{\tabcolsep}{5pt}
\resizebox{\linewidth}{!}{%
\begin{tabular}{@{}l r r r r r r r r r r@{}}
\toprule
& \multicolumn{7}{c}{Strict protocol} & \multicolumn{3}{c}{TrackEval, all predictions} \\
\cmidrule(lr){2-8}\cmidrule(l){9-11}
Variant & MOTA$\uparrow$ & IDF1$\uparrow$ & IDP$\uparrow$ & IDR$\uparrow$ & IDs$\downarrow$ & Prec.$\uparrow$ & Rec.$\uparrow$ & HOTA$\uparrow$ & DetA$\uparrow$ & AssA$\uparrow$ \\
\midrule
Full PHALP++ & 91.2 & 77.8 & 78.4 & 77.2 & 799 & 96.4 & 94.9 & 55.5 & 57.5 & 54.5 \\
\addlinespace[2pt]
\multicolumn{11}{@{}l}{\emph{association cue removed}} \\
w/o 3D appearance (texture) & 89.3 & 77.2 & 78.3 & 76.3 & 895 & 96.0 & 93.5 & 54.5 & 57.2 & 53.0 \\
w/o 3D pose & 89.5 & 79.2 & 80.3 & 78.3 & 804 & 96.0 & 93.6 & 55.4 & 57.3 & 54.7 \\
w/o location & 89.9 & 74.1 & 74.0 & 74.2 & 1086 & 95.0 & 95.4 & 54.1 & 57.1 & 51.8 \\
w/o nearness & 90.2 & 79.0 & 80.0 & 78.1 & 733 & 96.4 & 93.9 & 55.6 & 57.5 & 55.0 \\
\addlinespace[2pt]
\multicolumn{11}{@{}l}{\emph{memory cue removed}} \\
memory w/o face & 89.1 & 45.9 & 47.1 & 44.9 & 1367 & 96.9 & 92.4 & 39.4 & 57.6 & 28.3 \\
memory w/o body appearance & 92.2 & 69.0 & 69.3 & 68.6 & 1704 & 96.9 & 95.8 & 52.1 & 57.5 & 48.9 \\
\bottomrule
\end{tabular}}
\end{table*}

\Cref{tab:ablation} gives all metrics of the ablation discussed in \cref{sec:results_ablation}
adds paired intervals and splits it into short clips and full episodes.

Both memory cues are needed: without faces strict IDF1 is lower on every one of the 34 clips (by 36 and 26 points on the two
episodes), and without body appearance it drops by 9 points ($-$8.8 [$-$12.2, $-$5.4]) and is better on only 8 clips.
Of the intra-shot cues only location changes the 34-clip mean by more than its interval ($-$3.7 [$-$6.5, $-$0.9]); the intervals of
texture, pose and nearness include zero, and each is better on about half of the clips.
The full episodes behave differently from the short clips for location and nearness: removing location raises strict IDF1 on both
episodes (+6.6 and +3.0), and removing nearness on s01e06 (+7.5).
With two episodes these differences come without an interval; we keep the single configuration of \cref{tab:hparams} for all
videos.

\subsection{Hyperparameter sensitivity}
\label{sec:supp_sensitivity}

\begin{table*}[t]
\centering
\caption{Hyperparameter sensitivity on six 2-minute TBBT windows (three per episode). Each row moves one hyperparameter of the
final configuration below or above its value (in parentheses); everything else is unchanged. Strict IDF1 and strict MOTA are means
over the six clips and $\Delta$ is the change in strict IDF1; ID switches are totals; HOTA, AssA and DetA are from TrackEval on all
predictions, as in \cref{tab:ablation}.}
\label{tab:supp_sensitivity}
\small
\setlength{\tabcolsep}{5pt}
\begin{tabular}{@{}l l l r r r r r r r@{}}
\toprule
& Hyperparameter (value) & Tested & IDF1 & $\Delta$ & MOTA & ID sw. & HOTA & AssA & DetA \\
\midrule
\multicolumn{3}{@{}l}{PHALP++ (values of \cref{tab:hparams})} & 82.7 & & 94.8 & 64 & 59.7 & 60.7 & 60.0 \\
\midrule
$\tau_p$ & reader probability to accept a link (0.30) & 0.20 & 82.3 & $-$0.5 & 92.4 & 61 & 59.6 & 60.6 & 60.0 \\
 &  & 0.40 & 80.7 & $-$2.0 & 94.9 & 68 & 59.0 & 59.5 & 60.0 \\
\addlinespace[2pt]
$\tau_f^{b},\,\tau_f^{r}$ & face thresholds (0.30, 0.40) & 0.25, 0.35 & 82.7 & 0.0 & 94.5 & 64 & 59.7 & 60.7 & 60.0 \\
 &  & 0.35, 0.45 & 82.7 & $-$0.1 & 94.9 & 66 & 59.7 & 60.7 & 60.0 \\
\addlinespace[2pt]
$\beta_F$ & face factor weight (4) & 2 & 82.3 & $-$0.4 & 95.4 & 62 & 60.0 & 61.1 & 60.0 \\
 &  & 8 & 82.8 & 0.0 & 95.9 & 58 & 60.2 & 61.8 & 60.0 \\
\addlinespace[2pt]
$\tau_y$ & young-track absorption threshold (0.45) & 0.40 & 82.7 & 0.0 & 94.8 & 64 & 59.7 & 60.7 & 60.0 \\
 &  & 0.50 & 82.1 & $-$0.7 & 94.8 & 64 & 59.5 & 60.3 & 60.0 \\
\addlinespace[2pt]
$\tau_a$ & appearance threshold (0.50) & 0.40 & 82.2 & $-$0.5 & 91.5 & 60 & 59.0 & 59.4 & 60.0 \\
 &  & 0.60 & 82.2 & $-$0.5 & 95.6 & 65 & 59.6 & 60.7 & 60.0 \\
\addlinespace[2pt]
$\delta_x$ & exclusive admission margin (0.15) & 0.10 & 82.7 & 0.0 & 94.8 & 64 & 59.7 & 60.7 & 60.0 \\
 &  & 0.20 & 82.7 & 0.0 & 94.8 & 64 & 59.7 & 60.7 & 60.0 \\
\addlinespace[2pt]
-- & TransNetV2 boundary probability (0.3) & 0.2 & 82.7 & 0.0 & 94.8 & 64 & 59.7 & 60.7 & 60.0 \\
 &  & 0.5 & 82.7 & 0.0 & 94.8 & 64 & 59.7 & 60.7 & 60.0 \\
\addlinespace[2pt]
$T_{\mathrm{lost}}$ & frames unseen before retirement (200) & 100 & 80.8 & $-$2.0 & 92.3 & 61 & 58.7 & 58.5 & 59.9 \\
 &  & 400 & 82.5 & $-$0.2 & 94.9 & 65 & 59.6 & 60.4 & 60.0 \\
\bottomrule
\end{tabular}
\end{table*}

To see how much the results depend on the hand-set values, we move one hyperparameter at a time below and above its value and track
six 2-minute TBBT windows again, three per episode from its start, middle and end (\cref{tab:supp_sensitivity}).
Tracking is deterministic, so every difference comes from the changed value.
Fourteen of the sixteen settings change strict IDF1 by less than one point and HOTA by at most 0.7; DetA does not move, so all
changes are in the association.
The two exceptions are a stricter reader ($\tau_p=0.40$) and retiring tracks after 100 instead of 200 frames, which each cost 2.0
points of strict IDF1 and 0.7 and 1.0 points of HOTA.
Looser links cost precision more than identity: with $\tau_a=0.40$ or $\tau_p=0.20$ strict IDF1 falls by 0.5 points but strict MOTA
by 3.3 and 2.4.
The exclusive margin and the shot-boundary threshold have no effect on these clips, although the latter changes the detected
boundaries (for example 35, 47 and 57 on one window at 0.5, 0.3 and 0.2).
No setting is better than the final configuration by more than 0.1 points of strict IDF1; a larger face weight ($\beta_F=8$) gives
0.5 points of HOTA and six fewer identity switches, which on twelve minutes of video is too little to prefer it.

\section{Memory decisions on held-out datasets}
\label{sec:supp_reader_heldout}

\begin{table*}[t]
\centering
\caption{Memory decisions on held-out datasets (leave one dataset out, the reader's training recipe retrained per fold).
Pair AUC over candidate pairs; decision-level: right candidate ranked first (top-1) and links made at the operating point.}
\label{tab:reader}
\small
\setlength{\tabcolsep}{6pt}
\begin{tabular}{@{}l c c c c c c c c c@{}}
\toprule
& \multicolumn{6}{c}{Pair AUC} & \multicolumn{3}{c}{Decisions} \\
\cmidrule(lr){2-7}\cmidrule(lr){8-10}
Scorer & all & CHIRLA & Hannah & PersonPath & TBBT & gap $\geq$30\,s & top-1 & link P & link R \\
\midrule
Max face sim.\ & 59.4 & 49.9 & 51.9 & 49.9 & 57.0 & 68.0 & 83.4 & 98.2 & 57.1 \\
Hand-set rule & 81.2 & 49.9 & 56.6 & 50.0 & 81.4 & 64.9 & 84.6 & 96.9 & 77.4 \\
Memory reader & \textbf{87.5} & \textbf{76.2} & \textbf{78.7} & \textbf{93.4} & \textbf{88.8} & \textbf{84.6} & \textbf{92.5} & 93.7 & \textbf{87.1} \\
\bottomrule
\end{tabular}
\end{table*}

\Cref{tab:reader} gives the leave-one-dataset-out evaluation of the memory reader discussed in \cref{sec:results_reader};
\cref{sec:supp_reader_gap} splits it by situation.

\section{IDF1 versus video length}
\label{sec:supp_length}

\begin{table*}[t]
\centering
\small
\caption{Strict IDF1 (\%) as a function of video length, one block per setting ($n$ = clips). For separately run clips,
SAM 3 is prompted afresh in every clip; for the windows cut from one continuous run over a full TBBT episode, it is prompted
once at the start of the episode. Best non-oracle method per column in bold.}
\label{tab:length}
\setlength{\tabcolsep}{7pt}
\begin{tabular}{@{}l ccccccc@{}}
\toprule
\multicolumn{8}{@{}l}{\textbf{\emph{The Big Bang Theory}, separately run clips}} \\
Method & 2\,min & 3\,min & 5\,min & 20\,min & & & \\
 & {\scriptsize$n$=20} & {\scriptsize$n$=4} & {\scriptsize$n$=8} & {\scriptsize$n$=2} & & & \\
\cmidrule(r){1-1}\cmidrule(lr){2-5}
PHALP++ (ours) & \textbf{81.6} & \textbf{82.2} & \textbf{73.2} & \textbf{48.9} & & & \\
PHALP++ w/o memory reader & 62.3 & 60.2 & 47.0 & 33.1 & & & \\
PHALP + face cue & 32.9 & 36.4 & 22.6 & 11.5 & & & \\
PHALP & 29.8 & 29.8 & 19.6 & 11.2 & & & \\
\addlinespace[2pt]
MOTIP & 34.2 & 35.0 & 21.5 & 13.4 & & & \\
MeMOTR & 34.6 & 29.7 & 22.4 & 12.4 & & & \\
SambaMOTR & 35.1 & 33.8 & 23.5 & 12.4 & & & \\
\addlinespace[2pt]
SAM 3, GT-prompted (oracle) & 80.9 & 70.4 & 70.0 & 30.8 & & & \\
\addlinespace[3pt]\midrule
\multicolumn{8}{@{}l}{\textbf{\emph{Hannah and Her Sisters}, separately run clips}} \\
Method & 1\,min & 2\,min & 5\,min & 10\,min & 20\,min & & \\
 & {\scriptsize$n$=45} & {\scriptsize$n$=21} & {\scriptsize$n$=9} & {\scriptsize$n$=5} & {\scriptsize$n$=2} & & \\
\cmidrule(r){1-1}\cmidrule(lr){2-6}
PHALP++ (ours) & \textbf{83.4} & \textbf{78.2} & \textbf{66.6} & \textbf{60.3} & \textbf{55.3} & & \\
PHALP++ w/o memory reader & 82.2 & 76.4 & 62.2 & 55.3 & 45.6 & & \\
PHALP + face cue & 74.2 & 64.3 & 51.1 & 45.3 & 42.1 & & \\
PHALP & 69.8 & 61.5 & 48.7 & 41.9 & 38.5 & & \\
\addlinespace[2pt]
MOTIP & 63.0 & 56.2 & 48.7 & 47.1 & 39.9 & & \\
MeMOTR & 65.6 & 57.2 & 46.8 & 40.1 & 35.9 & & \\
SambaMOTR & 58.8 & 55.8 & 46.0 & 38.5 & 36.9 & & \\
\addlinespace[2pt]
SAM 3, GT-prompted (oracle) & 76.5 & 72.6 & 56.0 & 47.4 & 48.5 & & \\
\addlinespace[3pt]\midrule
\multicolumn{8}{@{}l}{\textbf{\emph{Titanic}, separately run clips} \ (clips with $\geq$50 labelled boxes)} \\
Method & 5\,min & 10\,min & 30\,min & & & & \\
 & {\scriptsize$n$=18} & {\scriptsize$n$=8} & {\scriptsize$n$=3} & & & & \\
\cmidrule(r){1-1}\cmidrule(lr){2-4}
PHALP++ (ours) & \textbf{41.4} & \textbf{29.7} & \textbf{22.0} & & & & \\
PHALP++ w/o memory reader & 31.7 & 21.5 & 17.6 & & & & \\
PHALP + face cue & 1.6 & 2.9 & 3.3 & & & & \\
PHALP & 2.4 & 3.2 & 0.0 & & & & \\
\addlinespace[2pt]
MOTIP & 7.6 & 3.7 & 3.8 & & & & \\
MeMOTR & 11.8 & 10.4 & 6.0 & & & & \\
SambaMOTR & 13.6 & 10.6 & 7.4 & & & & \\
\addlinespace[2pt]
SAM 3, GT-prompted (oracle) & 46.3 & 36.2 & 41.7 & & & & \\
\addlinespace[3pt]\midrule
\multicolumn{8}{@{}l}{\textbf{\emph{The Big Bang Theory}, windows of one continuous run} \ (two full episodes)} \\
Method & 0.25\,min & 0.5\,min & 1\,min & 2\,min & 5\,min & 10\,min & 20\,min \\
\cmidrule(r){1-1}\cmidrule(lr){2-8}
PHALP++ (ours) & \textbf{92.0} & \textbf{88.7} & \textbf{84.4} & \textbf{80.0} & \textbf{69.2} & \textbf{61.3} & \textbf{48.5} \\
PHALP++ w/o memory reader & 75.9 & 67.0 & 58.4 & 52.0 & 43.4 & 36.6 & 32.9 \\
PHALP + face cue & 70.2 & 57.4 & 42.9 & 32.9 & 20.8 & 15.5 & 11.3 \\
PHALP & 68.1 & 54.4 & 40.4 & 30.8 & 19.3 & 14.6 & 11.0 \\
\addlinespace[2pt]
MOTIP & 58.7 & 50.1 & 41.6 & 35.0 & 22.9 & 17.0 & 13.1 \\
MeMOTR & 62.2 & 53.0 & 42.9 & 34.3 & 21.9 & 16.8 & 12.1 \\
SambaMOTR & 57.7 & 48.2 & 39.9 & 33.4 & 22.8 & 17.3 & 12.5 \\
\addlinespace[2pt]
SAM 3, GT-prompted (oracle) & 42.0 & 40.5 & 39.2 & 37.7 & 35.3 & 33.9 & 30.6 \\
\bottomrule
\end{tabular}
\end{table*}

\Cref{tab:length} gives the numbers behind \cref{fig:time}.
On separately run clips every method degrades with length, but PHALP++ degrades most slowly and leads at every length on
all three edited datasets.
On windows of one continuous run the gap widens: the end-to-end trackers and PHALP fall below 15 strict IDF1 at 10 minutes, and
the once-prompted SAM~3 oracle is below PHALP++ already at 15-second windows because its objects have drifted onto other people.

\section{Identity over a full episode}
\label{sec:supp_timeline}

\begin{figure*}[p]
\centering
\includegraphics[width=\linewidth,height=0.80\textheight,keepaspectratio]{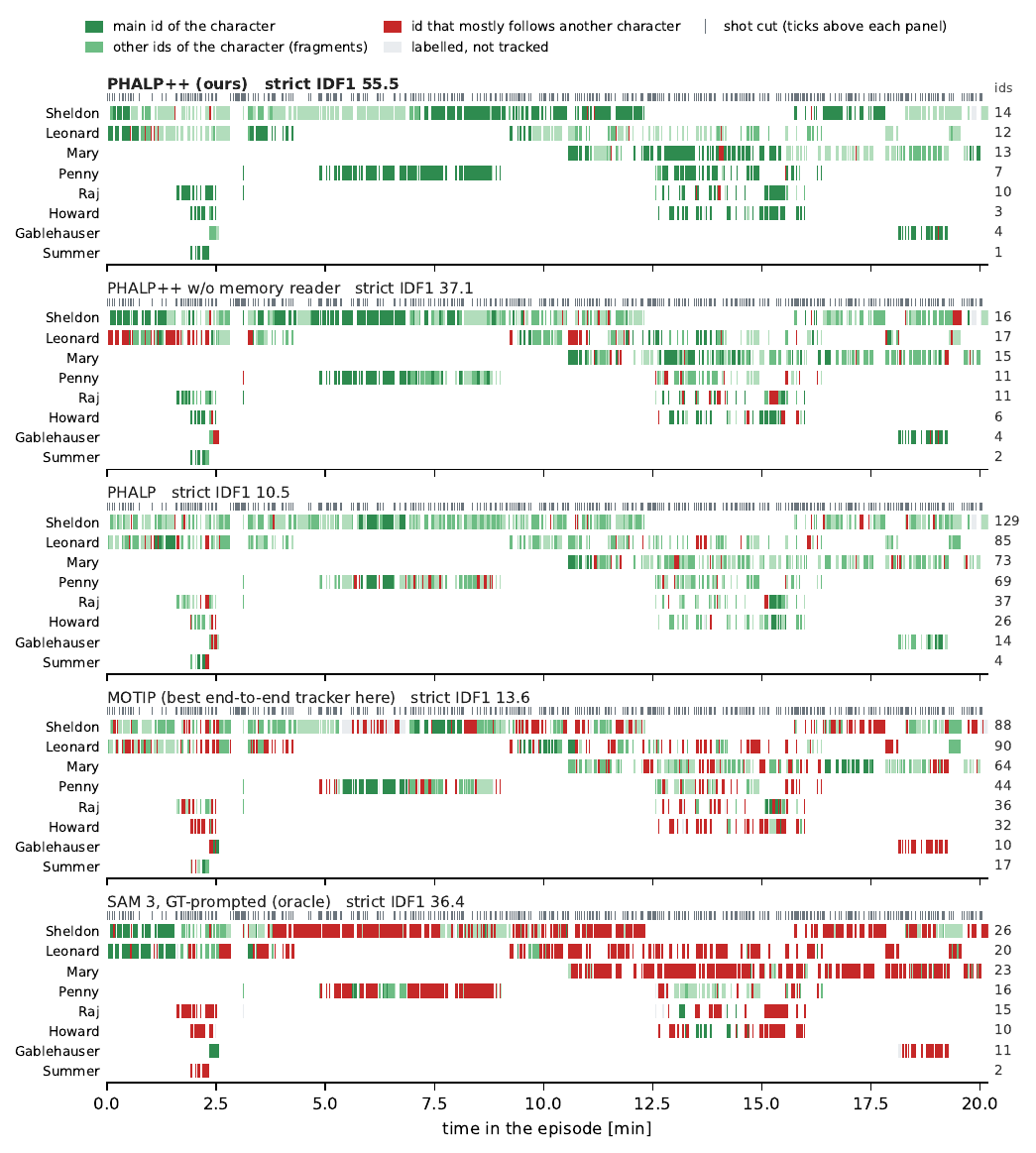}
\caption{\textbf{Who is who over a full TBBT episode} (s01e04, 20 minutes). One row per character with at least 400 labelled
frames, one panel per method (strict IDF1 on this episode in the panel title). In every labelled frame, labelled and predicted boxes
are matched one-to-one (Hungarian, IoU $\geq 0.5$, as for the long-range metrics), and every predicted identity is attributed to the
character it matches most often. Dark green: the character's main identity (its attributed identity with most frames); light greens: its other
attributed identities (fragments, in alternating shades); red: an identity attributed to another character; light grey: labelled
but not matched; white: not labelled. Ticks above each panel: the 354 shot cuts detected by PHALP++. Right: number of predicted
identities matched to the character. At about 9\% of the cuts the labelled boxes switch 1--8 frames away from the cut, so slivers
right at a cut can be label noise.}
\label{fig:supp_timeline}
\end{figure*}

\begin{figure*}[p]
\centering
\includegraphics[width=\linewidth,height=0.80\textheight,keepaspectratio]{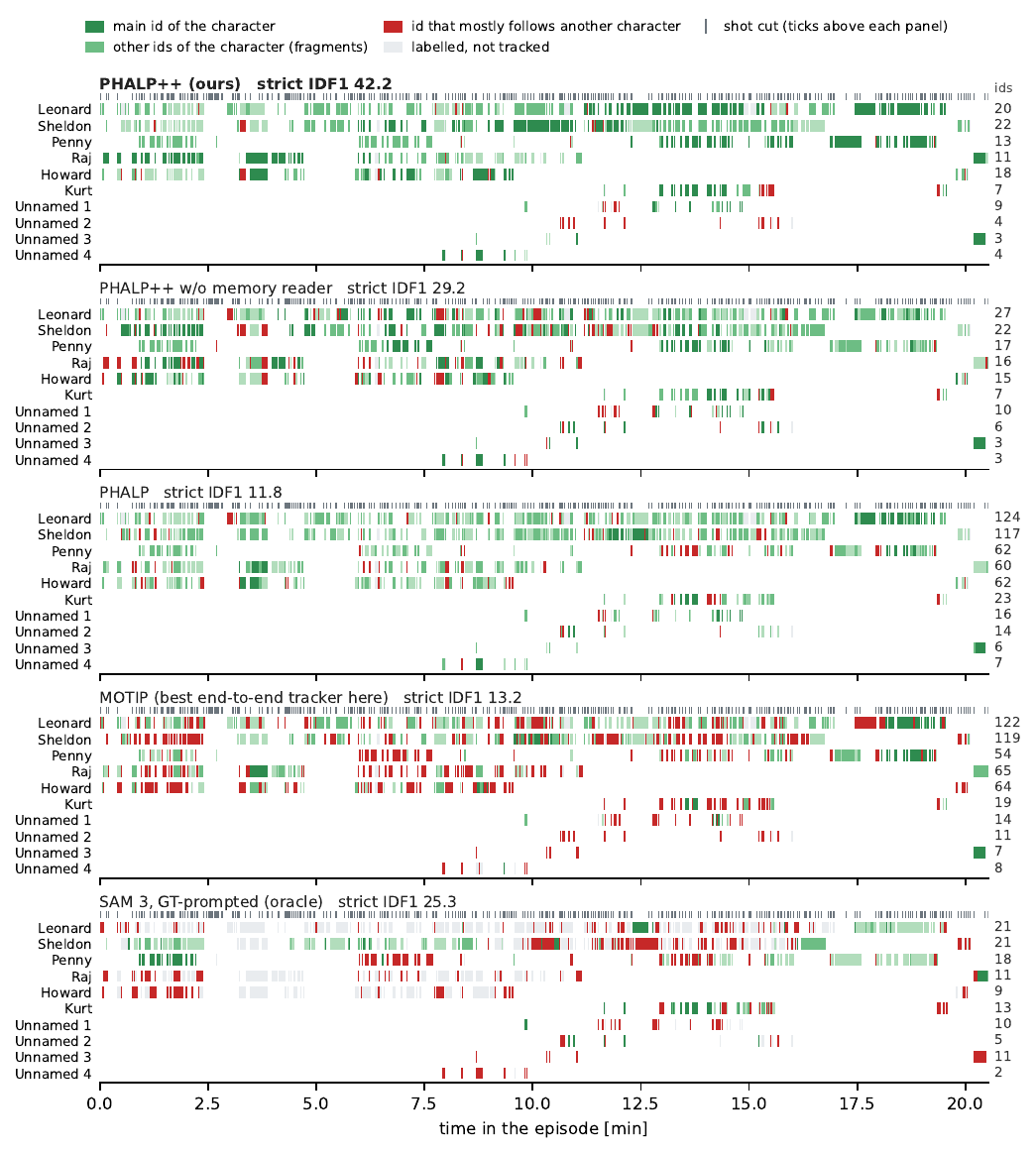}
\caption{As \cref{fig:supp_timeline}, for the second full episode (s01e06, 339 detected shot cuts). Characters that the labels
do not name are shown as \emph{Unnamed 1--4}.}
\label{fig:supp_timeline_e06}
\end{figure*}

\Cref{fig:supp_timeline} shows, frame by frame, which predicted identity follows each of the eight characters with at least 400
labelled frames in the TBBT episode s01e04.
PHALP++ uses 8.0 identities per character (1 to 14), against 54.6 for PHALP and 47.6 for MOTIP, and its main identity covers 55\% of
the labelled frames.
Its remaining errors are missed links rather than wrong merges: fragments cover 43\% of the frames (most for Leonard, whose main
identity covers only 22\%), whereas identities that mostly follow another character cover 1\%, against 10\% without the memory reader,
30\% for MOTIP and 42\% for the SAM~3 oracle, whose prompted objects drift onto other people (\cref{sec:supp_sam3}).
The second episode (\cref{fig:supp_timeline_e06}) shows the same pattern with more fragmentation: 11.1 identities per character,
the main identity on 42\% of the frames and identities of other characters on 3\%; SAM~3 does not track 53\% of the labelled frames.

\begin{figure*}[t]
\centering
\includegraphics[width=\linewidth]{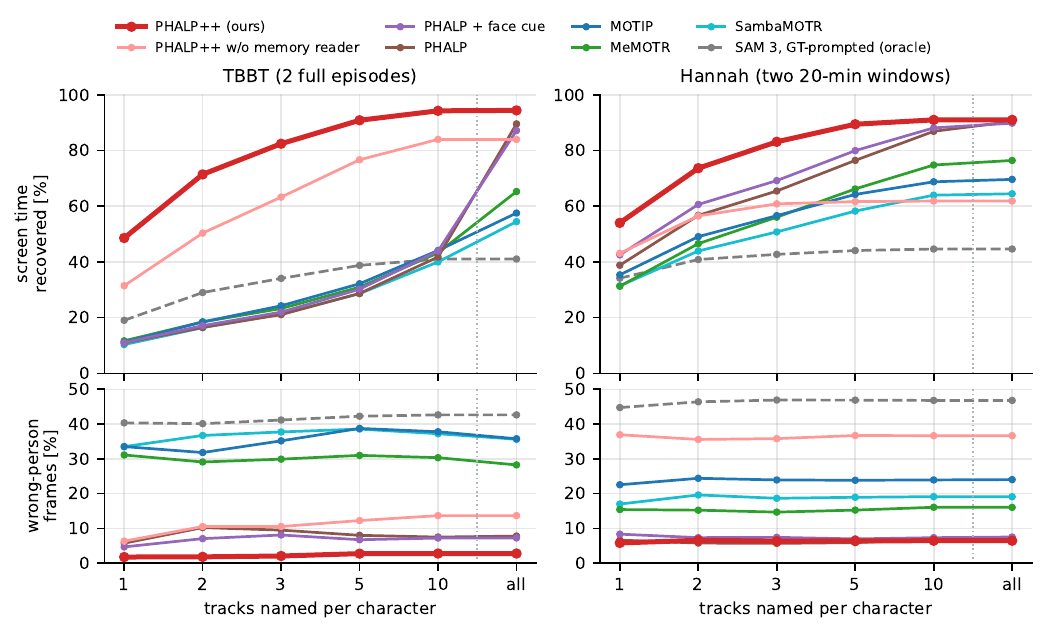}
\caption{\textbf{Screen time per character from named tracks.} Every predicted track is attributed to the labelled character it
matches most often (per-frame matching as in \cref{fig:supp_timeline}), and a user names the $k$ largest tracks of each character
(largest: most matched frames of that character; \emph{all}: every attributed track). Top: recovered screen time, the share of the
characters' labelled frames that are matched to their named tracks, pooled over characters (weighted by screen time). Bottom:
wrong-person frames, the share of the named tracks' matched frames that belong to another labelled character. TBBT: the two full
episodes s01e04 and s01e06; \emph{Hannah}: the two 20-minute windows.}
\label{fig:supp_screentime}
\end{figure*}

\paragraph{Application: screen time per character.}
Long-term identity is what makes it possible to measure, for instance, how long each character is on screen.
We simulate a user who names tracks: every predicted track is attributed to the character it matches most often, and the user names
the $k$ largest tracks of each character.
\Cref{fig:supp_screentime} reports the share of each character's labelled frames that the named tracks recover, and the share of
the named tracks' frames that show another labelled character.
With one name per character, PHALP++ recovers 48.6\% of the screen time on the two TBBT episodes and 54.0\% on the two \emph{Hannah}
windows, against 31.5\% and 43.1\% without the memory reader and at most 19.0\% and 42.5\% for the other methods; with five names it
recovers 90.8\% and 89.4\%.
Naming every track recovers almost as much for PHALP (89.5\% and 90.4\%), but takes a median of 39 names per main TBBT character
instead of 7.
The named tracks of PHALP++ are also clean: 1.8--2.8\% of their frames show another character on TBBT and 5.8--6.6\% on
\emph{Hannah}, on par with PHALP there (5.7--7.1\%), against 15--39\% for the end-to-end trackers and 40--47\% for SAM~3.
Without the memory reader this share reaches 37\% on \emph{Hannah}, where its named tracks absorb other characters.
\Cref{tab:supp_screentime} gives the result per character for s01e04.

\begin{table}[t]
\centering
\small
\caption{Screen time (minutes) of the characters of TBBT s01e04 recovered with one named track per character
(\cref{fig:supp_screentime}, $k=1$); in parentheses, minutes in which that track follows another labelled character.}
\label{tab:supp_screentime}
\setlength{\tabcolsep}{3pt}
\resizebox{\linewidth}{!}{%
\begin{tabular}{@{}l r r r r r r@{}}
\toprule
Character & Labelled & PHALP++ & w/o reader & PHALP & MOTIP & SAM~3 \\
\midrule
Sheldon & 11.3 & 5.3 (0.0) & 4.0 (0.3) & 0.7 (0.0) & 0.8 (0.2) & 3.0 (1.8) \\
Leonard & 5.9 & 1.3 (0.0) & 1.0 (0.1) & 0.4 (0.0) & 0.7 (0.5) & 2.3 (2.6) \\
Mary & 5.6 & 2.7 (0.0) & 1.8 (0.0) & 0.3 (0.0) & 0.7 (0.7) & 0.7 (0.1) \\
Penny & 4.6 & 4.4 (0.0) & 1.8 (0.0) & 0.5 (0.0) & 0.9 (0.4) & 1.0 (0.8) \\
Raj & 1.7 & 1.4 (0.0) & 0.6 (0.1) & 0.2 (0.0) & 0.3 (0.2) & 0.2 (0.5) \\
Howard & 1.6 & 1.4 (0.1) & 1.0 (0.2) & 0.1 (0.0) & 0.1 (0.1) & 0.4 (0.2) \\
Gablehauser & 0.9 & 0.6 (0.0) & 0.6 (0.0) & 0.1 (0.0) & 0.1 (0.0) & 0.2 (0.1) \\
Summer & 0.3 & 0.3 (0.0) & 0.2 (0.0) & 0.2 (0.0) & 0.1 (0.2) & 0.0 (0.0) \\
\midrule
All eight & 32.0 & 17.4 (0.1) & 11.1 (0.7) & 2.6 (0.0) & 3.7 (2.4) & 7.8 (6.0) \\
\bottomrule
\end{tabular}}
\end{table}

\section{Re-identification after an absence}
\label{sec:supp_reentry}

\subsection{Tracks: the same identity after an absence or a cut}

\begin{table*}[t]
\centering
\small
\caption{Re-identification on TBBT (34 clips) and \emph{Hannah} (83 clips).
An event is a pair of consecutive annotated sightings of a person separated by an absence of at least 1\,s or by a shot cut;
it is scored when the tracker matches the person on both sides (IoU $\geq 0.5$, \emph{Hannah}: the IoB criterion of strict IDF1).
\emph{Same id}: the identity after the event is the one the person had just before it.
\emph{Earlier id}: the identity after the event already existed before it and belongs mostly to this person (the same id, or an
older id of the same person).
Absences of at least 5 or 30\,s; ``cut'': events across a shot cut, for every tracker on the cuts detected by PHALP++ (TransNetV2),
with the identities read at least 8 frames away from the cut, inside the shots on either side.
Purity: share of a predicted identity's matched frames that belong to its majority person (mean over clips).
Events are pooled over clips (\%). Best non-oracle method in bold.}
\label{tab:supp_reentry}
\setlength{\tabcolsep}{3.5pt}
\resizebox{\linewidth}{!}{%
\begin{tabular}{@{}l ccc ccc c ccc ccc c@{}}
\toprule
& \multicolumn{7}{c}{TBBT} & \multicolumn{7}{c}{\emph{Hannah}} \\
\cmidrule(lr){2-8}\cmidrule(l){9-15}
& \multicolumn{3}{c}{Same id} & \multicolumn{3}{c}{Earlier id} & & \multicolumn{3}{c}{Same id} & \multicolumn{3}{c}{Earlier id} & \\
\cmidrule(lr){2-4}\cmidrule(lr){5-7}\cmidrule(lr){9-11}\cmidrule(lr){12-14}
Method & $\geq$5\,s & $\geq$30\,s & cut & $\geq$5\,s & $\geq$30\,s & cut & Purity & $\geq$5\,s & $\geq$30\,s & cut & $\geq$5\,s & $\geq$30\,s & cut & Purity \\
\midrule
PHALP++ (ours) & \textbf{67.7} & \textbf{38.9} & \textbf{81.2} & \textbf{91.7} & \textbf{71.3} & \textbf{94.6} & \textbf{97.9} & 41.3 & 15.9 & \textbf{39.8} & \textbf{80.0} & \textbf{57.4} & \textbf{73.8} & \textbf{95.8} \\
PHALP++ w/o reader & 51.7 & 21.1 & 52.0 & 85.2 & 56.0 & 87.3 & 93.5 & \textbf{46.6} & \textbf{19.9} & 36.3 & 65.1 & 44.8 & 60.5 & 88.0 \\
PHALP + face cue & 15.5 & 0.0 & 24.1 & 44.7 & 36.3 & 54.3 & 95.5 & 24.7 & 6.2 & 9.4 & 64.8 & 35.8 & 50.6 & 94.7 \\
PHALP & 12.2 & 0.0 & 18.8 & 37.8 & 34.3 & 47.9 & 95.8 & 23.7 & 2.8 & 9.1 & 62.8 & 36.5 & 46.3 & 95.1 \\
MOTIP & 25.8 & 4.8 & 42.2 & 47.2 & 27.9 & 63.2 & 77.9 & 28.0 & 7.6 & 25.5 & 53.1 & 26.1 & 51.4 & 83.7 \\
MeMOTR & 19.7 & 1.0 & 40.0 & 47.1 & 41.6 & 61.9 & 84.2 & 20.2 & 2.4 & 19.0 & 51.9 & 28.1 & 49.8 & 89.8 \\
SambaMOTR & 25.6 & 2.3 & 46.4 & 48.8 & 34.5 & 64.7 & 80.4 & 18.8 & 4.9 & 16.9 & 42.7 & 17.9 & 37.8 & 88.1 \\
\midrule
SAM 3 (oracle) & 60.2 & 34.2 & 64.8 & 78.9 & 51.9 & 83.2 & 80.8 & 56.3 & 34.5 & 40.0 & 72.8 & 54.9 & 64.6 & 88.6 \\
\bottomrule
\end{tabular}}
\end{table*}

\begin{figure*}[t]
\centering
\includegraphics[width=\linewidth]{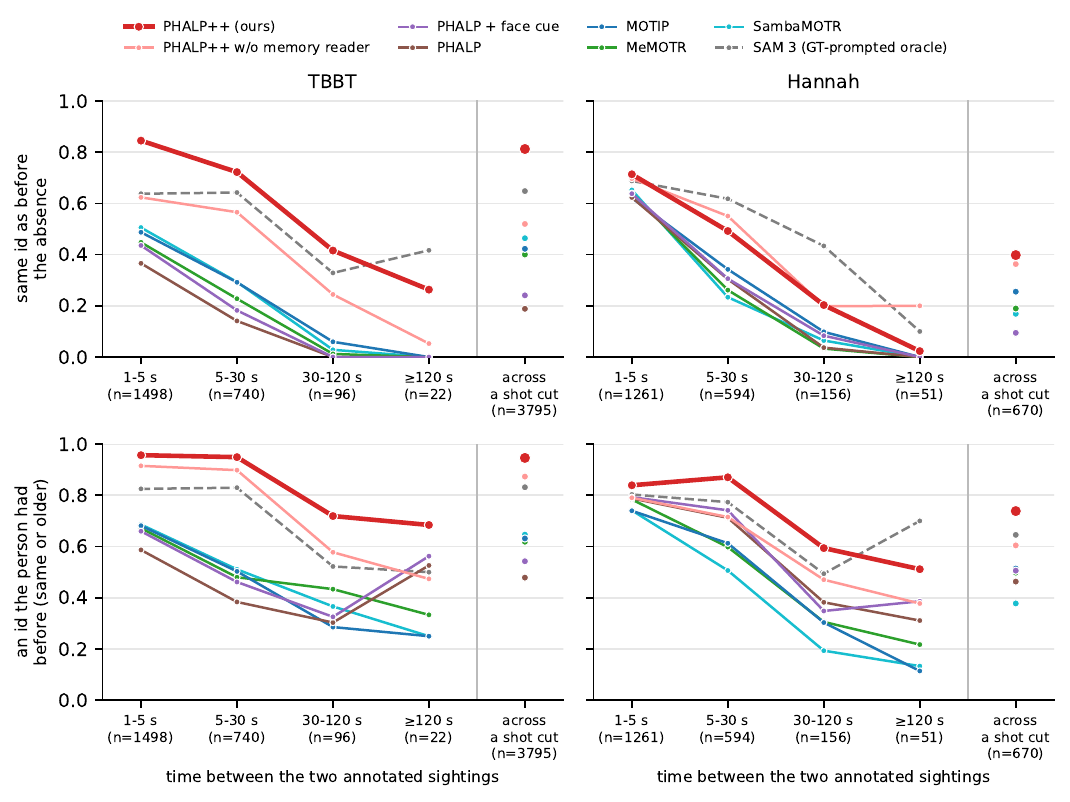}
\caption{Re-identification as a function of the time between two annotated sightings of a person, and across a shot cut (right of
each panel), for the events of \cref{tab:supp_reentry}.
\emph{Top:} the identity after the absence is the one the person had just before it.
\emph{Bottom:} it is an identity the person already had (the same one or an older one).
$n$ = events in the bin; each tracker is scored on the events in which it matches the person on both sides.
The person may be on screen but unlabelled during an absence (\emph{e.g.}\ seen from behind in \emph{Hannah}, whose labels are faces
and upper bodies).}
\label{fig:supp_reentry}
\end{figure*}

The strict IDF1 of \cref{tab:main} pools all frames; \cref{tab:supp_reentry} and \cref{fig:supp_reentry} isolate the moments that
decide it, when a person comes back after an absence or appears in a new shot.
On TBBT, PHALP++ gives a person the identity they had before in 81\% of the events across a cut and in 39\% of those after an
absence of 30\,s or more, against 52\% and 21\% without the memory reader, 40--46\% and at most 5\% for the end-to-end trackers, and
65\% and 34\% for the SAM~3 oracle.
PHALP mostly fails by starting a new identity and the end-to-end trackers by handing the returning person the identity of someone
else (after 5\,s or more: 403 of 699 and 311 of 555 failures for PHALP and MOTIP); PHALP++ makes 66 such errors in 795 events, and its
identities are the purest (97.9\%).

On \emph{Hannah} the picture is mixed.
Across cuts PHALP++ is on par with the oracle (39.8\% against 40.0\%) and above every other tracker, but after an absence it keeps
the same identity less often than without the reader (41.3\% against 46.6\% after 5\,s or more, 15.9\% against 19.9\% after 30\,s
or more; the 95\% bootstrap intervals over clips overlap) and than SAM~3 (56.3\% and 34.5\%).
Most of these failures give the person an older identity of their own (286 of 434 failures): the person had been split before the
absence, and the memory returns them to their earlier identity rather than to the most recent fragment.
Without the reader, failures more often hand the person the identity of somebody else (242 against 71 events), and its identities
are less pure (88.0\% against 95.8\%).
Counting any identity the person already had, PHALP++ is the best tracker in every \emph{Earlier id} column of
\cref{tab:supp_reentry}, the oracle included (\emph{Hannah}: 80.0\% after 5\,s or more, against 65.1\% without the reader and 72.8\% for SAM~3).

\subsection{Memory decisions by time since last seen}
\label{sec:supp_reader_gap}

\begin{figure*}[t]
\centering
\includegraphics[width=\linewidth]{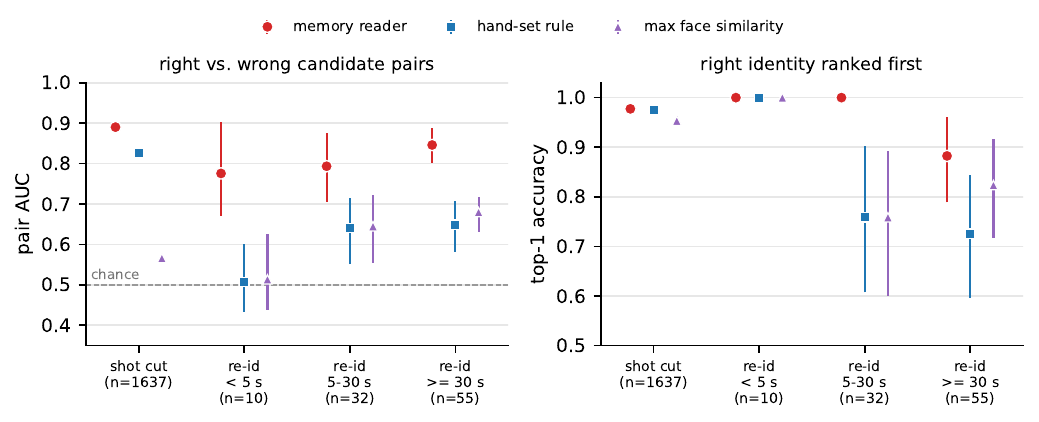}
\caption{Memory decisions on held-out datasets (leave one dataset out, \cref{tab:reader}), split by situation: a detection on the
first frame of a new shot (all tracks are candidates), or the re-identification of a track last seen less than 5\,s, 5--30\,s or at
least 30\,s earlier ($n$ = held-out decisions).
\emph{Left:} pair AUC over the candidate pairs of the situation.
\emph{Right:} share of the decisions with a true candidate in which that candidate is ranked first.
Bars: 95\% bootstrap intervals over decisions.
The 766 decisions in which the tracker that collected the data started a new track are left out, because they are selected by its
hand-set memory (it linked none of them).}
\label{fig:supp_reader_gap}
\end{figure*}

\Cref{fig:supp_reader_gap} splits the held-out evaluation of \cref{tab:reader} by situation.
Most decisions are at shot cuts (1{,}637 of 2{,}500); there all three scorers rank the right identity first in 95--98\% of the
decisions, and the reader's advantage is in separating right from wrong candidates (pair AUC 89.0 against 82.5 for the rule).
Re-identifications are rarer (97 held-out decisions) but are where the scorers differ.
For tracks last seen 5--30\,s earlier the reader ranks the right identity first in all 29 decisions that have one (rule and face
similarity: 76\%), and for tracks last seen at least 30\,s earlier in 88\% of 51 (rule: 73\%, face similarity: 82\%).
At the operating point it then links 90\% and 65\% of these returning people (rule: 66\% and 41\%) at 96\% and 94\% precision (rule:
95\% and 96\%).
Outside cuts the rule accepts a re-identification only on a face match, so it cannot link people who return without a usable face;
the reader also uses body appearance and the state of the track.
Below 5\,s there are only 10 held-out decisions, all ranked correctly by every scorer.

\section{Qualitative examples}
\label{sec:supp_qual}

\begin{figure*}[p]
\centering
\includegraphics[width=\linewidth,height=0.79\textheight,keepaspectratio]{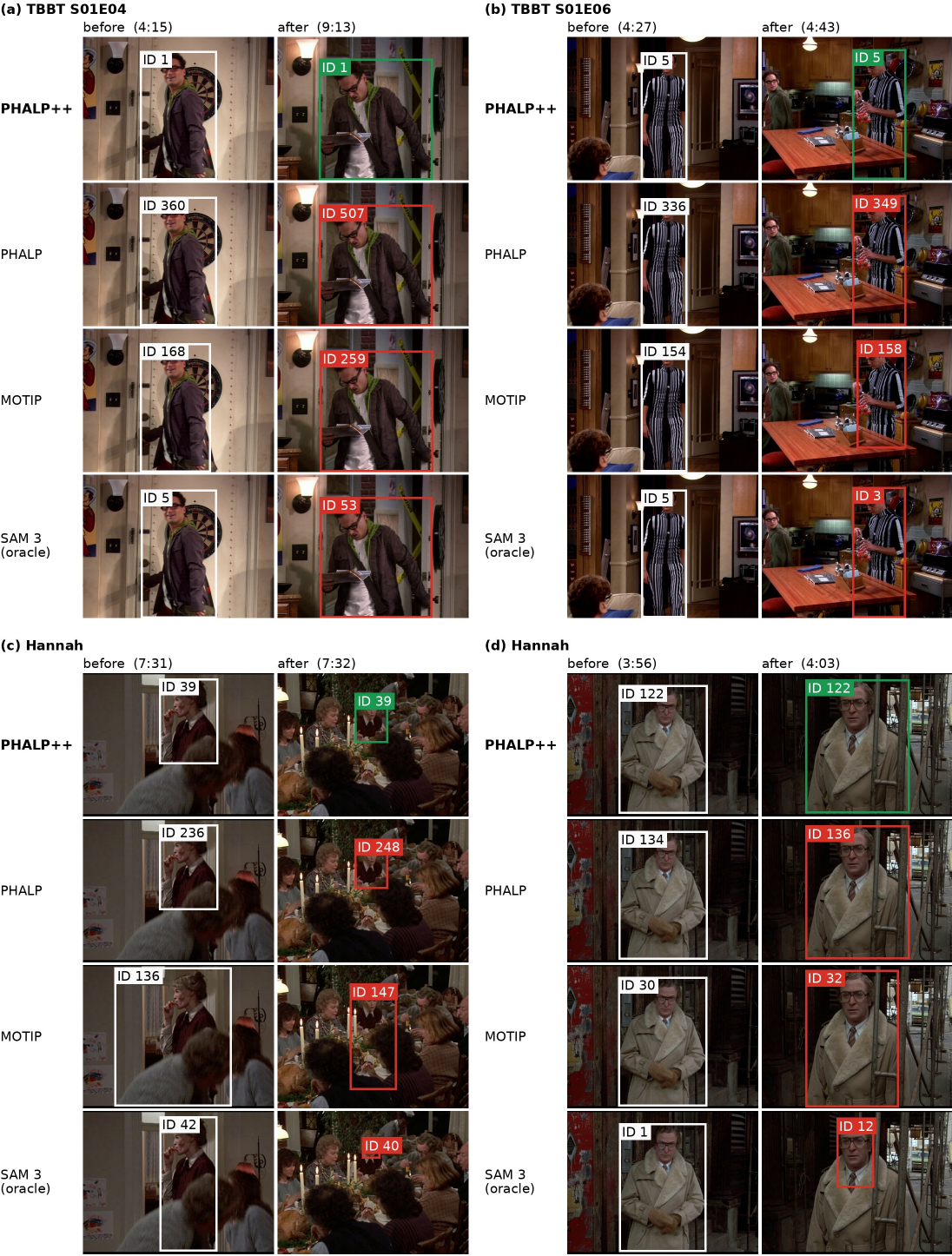}
\caption{\textbf{Identity kept across shot cuts and absences.} Each block shows the last labelled frame of a person before an
absence or shot cut and the first one after (time in the episode or \emph{Hannah} window), for PHALP++, PHALP, MOTIP (the
strongest end-to-end tracker on these videos by strict IDF1) and the SAM~3 oracle. Boxes give the tracker's identity: white
before; green if it is the same after, red if it changed (a new identity, or one held earlier by someone else).
(a)~Leonard comes back through the same door after 4\,min\,58\,s and 72 shot cuts; SAM~3 gives him the identity of an extra.
(b)~Sheldon, last seen in the living room, is in the kitchen 15\,s and 7 shot cuts later; SAM~3 gives him Howard's identity.
(c)~Across a cut from a medium shot to a crowded dinner table, Hannah keeps her identity in PHALP++ only; SAM~3 gives her the
identity of her sister Lee.
(d)~Elliot, seen from another angle 6\,s and 2 shot cuts later (second \emph{Hannah} window); SAM~3 gives him Holly's identity.
In all four, PHALP with the face cue, MeMOTR and SambaMOTR do not keep the identity either.}
\label{fig:supp_qual_success}
\end{figure*}

\begin{figure*}[p]
\centering
\includegraphics[width=\linewidth,height=0.79\textheight,keepaspectratio]{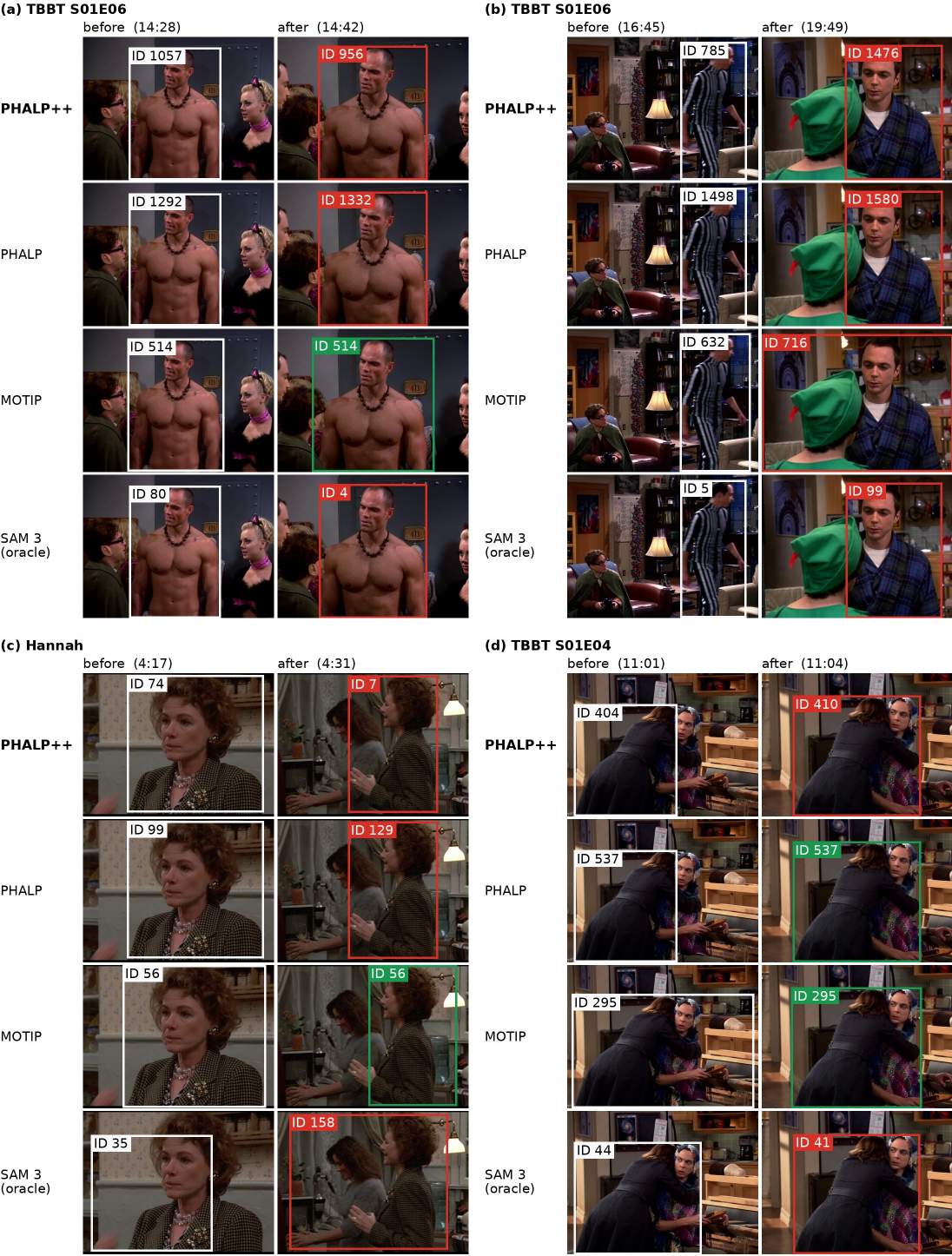}
\caption{\textbf{Failures of PHALP++} (same layout as \cref{fig:supp_qual_success}; in (b) and (c) the frame shown is a few
frames away from the event frame, in the same shot, so that every tracker has a box).
(a)~Kurt had received a second identity (1057) earlier in the episode; after this cut, PHALP++ links him back to his first
identity (956), which counts as a switch. MOTIP keeps its identity; SAM~3 also returns him to an older identity of his own.
(b)~After a costume change and 3 minutes off screen, PHALP++, PHALP and MOTIP all start a new identity for Sheldon, and SAM~3
gives him Penny's.
(c)~Holly, seen from the side after two cuts, is given the identity PHALP++ had used for her sister Lee; MOTIP keeps Holly's
identity, and SAM~3 returns her to an older identity of her own.
(d)~While Mary hugs Sheldon her face is hidden; across the two cuts of the 1.5\,s exchange PHALP++ starts a new identity, while
PHALP and MOTIP keep theirs and SAM~3 gives her Leonard's.}
\label{fig:supp_qual_failure}
\end{figure*}

\Cref{fig:supp_qual_success,fig:supp_qual_failure} show examples of failure cases and correct associations found automatically on the two full TBBT episodes and the
two 20-minute \emph{Hannah} windows. For more detail on failure cases please see \cref{sec:supp_failures}.

\section{Split identities, mislabelled tracks, and offline clustering}
\label{sec:supp_offline}

PHALP++ is online: a person who is not recognised when they come back keeps a second identity for the rest of the clip.
This section asks what the errors of each tracker are made of, identities that are \emph{split} or identities that sit on the
wrong person, and how much of the error would go away if the identities were merged once the clip has ended.

\subsection{What merging the split identities would recover}
\label{sec:supp_merge}

\begin{table*}[t]
\centering
\small
\caption{Strict IDF1 (\%, mean over clips) of every tracker as tracked in online setting, and after an oracle merge of its split identities:
each track is assigned to the labelled person it covers most often, all tracks of a person receive one identity, and the result is
scored by the unchanged strict protocol. Only whole tracks are merged, so a track that covers two people stays wrong.
Left: the five benchmarks (clips as in \cref{tab:full}; \emph{Hannah}: the 82 clips with labelled boxes). Right: the longest
clips (the two TBBT episodes, the two 20-minute \emph{Hannah} clips, the three 30-minute Titanic clips).
Last row: PHALP++ followed by the offline clustering of \cref{sec:supp_cluster}, which uses no ground truth.}
\label{tab:supp_merge}
\setlength{\tabcolsep}{4pt}
\resizebox{\linewidth}{!}{%
\begin{tabular}{@{}l rr rr rr rr rr @{\hspace{10pt}} rr rr rr@{}}
\toprule
& \multicolumn{2}{c}{TBBT} & \multicolumn{2}{c}{\emph{Hannah}} & \multicolumn{2}{c}{Titanic} & \multicolumn{2}{c}{PoseTrack21} & \multicolumn{2}{c}{DanceTrack} & \multicolumn{2}{c}{TBBT 20\,min} & \multicolumn{2}{c}{\emph{Hannah} 20\,min} & \multicolumn{2}{c}{Titanic 30\,min} \\
\cmidrule(lr){2-3}\cmidrule(lr){4-5}\cmidrule(lr){6-7}\cmidrule(lr){8-9}\cmidrule(lr){10-11}\cmidrule(lr){12-13}\cmidrule(lr){14-15}\cmidrule(l){16-17}
Method & tracked & merged & tracked & merged & tracked & merged & tracked & merged & tracked & merged & tracked & merged & tracked & merged & tracked & merged \\
\midrule
PHALP++ (ours) & 77.8 & 95.3 & 78.2 & 94.5 & 36.1 & 77.3 & 72.4 & 74.5 & 59.6 & 67.1 & 48.9 & 94.2 & 55.3 & 92.6 & 22.0 & 71.9 \\
PHALP++ w/o memory reader & 56.8 & 89.1 & 76.0 & 84.6 & 27.4 & 67.6 & 69.2 & 70.5 & 51.5 & 53.4 & 33.1 & 82.9 & 45.6 & 61.9 & 17.6 & 61.1 \\
PHALP + face cue & 29.6 & 86.3 & 66.6 & 91.2 & 2.1 & 71.3 & 70.8 & 73.9 & 55.6 & 63.6 & 11.5 & 86.6 & 42.1 & 89.7 & 3.3 & 68.2 \\
PHALP & 26.3 & 87.7 & 62.9 & 91.4 & 2.4 & 76.1 & 69.6 & 74.5 & 48.6 & 63.3 & 11.2 & 87.0 & 38.5 & 90.5 & 0.0 & 72.0 \\
\addlinespace[2pt]
MOTIP & 30.1 & 48.1 & 58.2 & 71.7 & 6.1 & 36.7 & 65.7 & 66.1 & 72.1 & 75.6 & 13.4 & 46.7 & 39.9 & 70.7 & 3.8 & 37.8 \\
MeMOTR & 29.9 & 61.1 & 59.1 & 82.1 & 10.8 & 49.8 & 69.4 & 70.3 & 70.8 & 78.1 & 12.4 & 56.8 & 35.9 & 81.7 & 6.0 & 47.9 \\
SambaMOTR & 30.9 & 50.8 & 54.9 & 70.7 & 12.1 & 41.7 & 66.6 & 67.2 & 67.9 & 71.8 & 12.4 & 49.2 & 36.9 & 68.9 & 7.4 & 41.6 \\
\addlinespace[2pt]
SAM 3, GT-prompted (oracle) & 74.1 & 79.1 & 70.8 & 74.0 & 43.1 & 46.8 & 87.1 & 87.4 & 78.1 & 79.3 & 30.8 & 43.5 & 48.5 & 50.6 & 41.7 & 48.4 \\
\midrule
PHALP++ + offline clustering (no ground truth) & 93.2 & -- & 90.3 & -- & 64.3 & -- & 71.4 & -- & 62.9 & -- & 92.1 & -- & 89.0 & -- & 54.5 & -- \\
\bottomrule
\end{tabular}}
\end{table*}

\Cref{tab:supp_merge} gives the strict IDF1 of every tracker before and after a perfect merge of its tracks.
The merge uses the ground truth: a track is assigned to the labelled person it covers most often (the vote of the strict protocol
with its 50\% margin, but without the minimum of five votes, so that short tracks and tracks seen on few labelled keyframes are
merged too), and all tracks of a person receive one identity; where two merged tracks are output in the same frame, the box of the
longer one is kept.
The merged output is then scored like any tracker output.

After the merge PHALP++ reaches 95.3 on TBBT, 94.5 on \emph{Hannah} and 77.3 on Titanic
(from 77.8, 78.2 and 36.1), and 94.2, 92.6 and 71.9 on the longest clips
(from 48.9, 55.3 and 22.0): on edited video, almost all of its identity error is split identities.
The same holds for PHALP (87.7, 91.4 and 76.1 after the merge), whose tracks are also mostly on one person, but
PHALP needs 8.3 tracks per labelled person on TBBT where PHALP++ needs 2.2, and on Titanic so few of its tracks
last long enough to be scored that it has 2.4 before the merge.
The end-to-end trackers stay at 48.1--61.1 on TBBT, 70.7--82.1 on \emph{Hannah} and 36.7--49.8 on Titanic
after the merge, and the SAM~3 oracle gains 5.0, 3.2 and 3.7 points: their identities move between people, which no merge of whole tracks repairs.
Without the memory reader PHALP++ is 6.2, 9.9 and 9.7 points lower after the merge than with it,
so the reader contributes pure tracks, not only fewer of them.
On PoseTrack21, whose clips are a few seconds long, the merge moves no tracker by more than 4.9 points; on DanceTrack it moves PHALP++ from 59.6 to 67.1,
still below the end-to-end trackers as tracked.

\subsection{Failure cases}
\label{sec:supp_failures}

\begin{table*}[t]
\centering
\small
\caption{What happens to the labelled boxes (\%, mean over clips; each row of a benchmark sums to 100).
A track belongs to the labelled person it covers most often, and the \emph{principal} track of a person is the one of their tracks
that covers them longest.
\emph{Correct}: the box is covered by the person's principal track.
\emph{Split}: by another track of the same person (an extra identity; the oracle merge of \cref{tab:supp_merge} repairs these).
\emph{Wrong}: by a track that belongs to another person.
\emph{Mixed}: by a track that has no majority person.
\emph{Missed}: no predicted box matches (IoU $\geq 0.5$; \emph{Hannah}: the IoB criterion of strict IDF1).}
\label{tab:supp_anatomy}
\setlength{\tabcolsep}{4pt}
\resizebox{\linewidth}{!}{%
\begin{tabular}{@{}l rrrrr @{\hspace{10pt}} rrrrr @{\hspace{10pt}} rrrrr@{}}
\toprule
& \multicolumn{5}{c}{TBBT} & \multicolumn{5}{c}{\emph{Hannah}} & \multicolumn{5}{c}{Titanic} \\
\cmidrule(lr){2-6}\cmidrule(lr){7-11}\cmidrule(l){12-16}
Method & Correct & Split & Wrong & Mixed & Missed & Correct & Split & Wrong & Mixed & Missed & Correct & Split & Wrong & Mixed & Missed \\
\midrule
PHALP++ (ours) & 77.2 & 17.4 & 1.8 & 1.0 & 2.7 & 76.7 & 16.0 & 1.6 & 2.9 & 2.7 & 33.9 & 41.5 & 2.8 & 2.6 & 19.2 \\
PHALP++ w/o memory reader & 56.5 & 31.6 & 4.2 & 5.2 & 2.5 & 71.4 & 8.0 & 5.3 & 12.9 & 2.4 & 25.7 & 42.7 & 7.5 & 10.9 & 13.2 \\
PHALP + face cue & 28.4 & 54.7 & 3.2 & 7.8 & 5.9 & 63.9 & 24.2 & 2.1 & 6.9 & 2.9 & 11.8 & 56.1 & 2.0 & 7.0 & 23.1 \\
PHALP & 25.5 & 59.8 & 2.8 & 9.3 & 2.6 & 61.0 & 29.0 & 2.3 & 5.0 & 2.7 & 11.0 & 64.0 & 1.3 & 7.4 & 16.3 \\
\addlinespace[2pt]
MOTIP & 23.4 & 15.6 & 8.9 & 41.4 & 10.7 & 50.7 & 13.0 & 6.8 & 18.8 & 10.8 & 12.4 & 22.0 & 4.9 & 26.6 & 34.1 \\
MeMOTR & 24.9 & 26.5 & 8.1 & 31.0 & 9.5 & 52.6 & 21.9 & 5.1 & 11.9 & 8.5 & 14.7 & 32.6 & 3.9 & 14.8 & 34.1 \\
SambaMOTR & 23.5 & 16.4 & 8.6 & 35.9 & 15.5 & 45.8 & 13.7 & 4.6 & 13.4 & 22.5 & 14.6 & 23.6 & 4.7 & 22.0 & 35.1 \\
\addlinespace[2pt]
SAM 3, GT-prompted (oracle) & 74.5 & 2.4 & 3.8 & 6.7 & 12.6 & 66.7 & 2.3 & 3.1 & 10.4 & 17.4 & 41.9 & 2.2 & 8.3 & 16.1 & 31.5 \\
\bottomrule
\end{tabular}}

\vspace{4pt}
\begin{tabular}{@{}l rrrrr @{\hspace{10pt}} rrrrr@{}}
\toprule
& \multicolumn{5}{c}{PoseTrack21} & \multicolumn{5}{c}{DanceTrack} \\
\cmidrule(lr){2-6}\cmidrule(l){7-11}
Method & Correct & Split & Wrong & Mixed & Missed & Correct & Split & Wrong & Mixed & Missed \\
\midrule
PHALP++ (ours) & 64.3 & 2.1 & 1.0 & 6.1 & 26.5 & 50.6 & 6.9 & 6.2 & 18.9 & 17.5 \\
PHALP++ w/o memory reader & 60.8 & 1.5 & 1.9 & 10.5 & 25.4 & 41.5 & 2.7 & 10.3 & 28.4 & 17.1 \\
PHALP + face cue & 62.6 & 3.0 & 0.8 & 6.7 & 26.8 & 45.5 & 7.4 & 6.5 & 23.0 & 17.5 \\
PHALP & 61.4 & 4.9 & 0.7 & 6.9 & 26.2 & 39.6 & 13.3 & 6.7 & 23.0 & 17.4 \\
\addlinespace[2pt]
MOTIP & 58.4 & 1.2 & 3.3 & 13.7 & 23.4 & 64.8 & 3.5 & 5.1 & 18.2 & 8.3 \\
MeMOTR & 60.7 & 1.1 & 2.0 & 8.7 & 27.4 & 63.6 & 7.0 & 4.4 & 13.8 & 11.3 \\
SambaMOTR & 57.7 & 0.6 & 2.3 & 9.7 & 29.6 & 59.5 & 3.9 & 5.8 & 20.0 & 10.8 \\
\addlinespace[2pt]
SAM 3, GT-prompted (oracle) & 85.2 & 0.1 & 0.5 & 3.9 & 10.3 & 74.2 & 0.2 & 2.7 & 5.5 & 17.3 \\
\bottomrule
\end{tabular}
\end{table*}

\begin{table}[t]
\centering
\small
\caption{Where split identities start, on TBBT and \emph{Hannah}. A split is the first frame in which a new track of a labelled
person covers them, for every track of the person but the earliest. $n$: splits, summed over clips; /1k: per 1{,}000 labelled
boxes. Share of the splits (\%) that start within a shot (the person was covered at most 1\,s earlier in the same shot), across a
shot cut (at most 1\,s earlier, on the other side of a cut) or after an absence of more than 1\,s. Cuts as in
\cref{tab:supp_reentry}.
Bottom: the splits of PHALP++ by the face of the new track: a usable face (quality $\geq q_{\min}^{r}$, \cref{tab:hparams}) within
its first 30 frames (\emph{at start}), only later, or never; share of the splits and of the labelled boxes that the new tracks
cover. The median absence before a split of PHALP++ that follows an absence is 9\,s on both benchmarks.}
\label{tab:supp_splits}
\setlength{\tabcolsep}{3pt}
\resizebox{\linewidth}{!}{%
\begin{tabular}{@{}l rrrrr @{\hspace{8pt}} rrrrr@{}}
\toprule
& \multicolumn{5}{c}{TBBT} & \multicolumn{5}{c}{\emph{Hannah}} \\
\cmidrule(lr){2-6}\cmidrule(l){7-11}
Method & $n$ & /1k & shot & cut & abs. & $n$ & /1k & shot & cut & abs. \\
\midrule
PHALP++ (ours) & 392 & 1.2 & 19 & 17 & 64 & 717 & 1.4 & 39 & 3 & 59 \\
PHALP++ w/o memory reader & 397 & 1.2 & 14 & 37 & 49 & 189 & 0.4 & 37 & 6 & 57 \\
PHALP + face cue & 1966 & 6.0 & 6 & 28 & 66 & 1023 & 2.0 & 26 & 4 & 70 \\
PHALP & 2321 & 7.0 & 13 & 29 & 58 & 1380 & 2.7 & 43 & 3 & 54 \\
\addlinespace[2pt]
MOTIP & 1281 & 3.9 & 43 & 5 & 52 & 1278 & 2.5 & 58 & 0 & 42 \\
MeMOTR & 1033 & 3.1 & 10 & 9 & 82 & 1022 & 2.0 & 26 & 1 & 73 \\
SambaMOTR & 613 & 1.9 & 8 & 9 & 83 & 591 & 1.2 & 10 & 0 & 90 \\
\addlinespace[2pt]
SAM 3, GT-prompted (oracle) & 41 & 0.1 & 46 & 5 & 49 & 104 & 0.2 & 43 & 2 & 55 \\
\bottomrule
\end{tabular}}

\vspace{4pt}
\begin{tabular}{@{}l rrr @{\hspace{8pt}} rrr@{}}
\toprule
& \multicolumn{3}{c}{TBBT} & \multicolumn{3}{c}{\emph{Hannah}} \\
\cmidrule(lr){2-4}\cmidrule(l){5-7}
PHALP++: usable face & at start & later & never & at start & later & never \\
\midrule
Splits (\%) & 50 & 19 & 31 & 45 & 21 & 34 \\
Boxes of the new tracks (\%) & 59 & 38 & 4 & 54 & 39 & 6 \\
\bottomrule
\end{tabular}
\end{table}

\Cref{tab:supp_anatomy} sorts every labelled box by what covers it, and \cref{tab:supp_splits} shows where the split identities
start.
The distirbution of failure cases is in the \Cref{tab:supp_anatomy} and \cref{tab:supp_splits}; here we describe the typical cases.

\paragraph{PHALP++.}
The typical failure of PHALP++ is a split: a person who is already known gets a new identity.
On TBBT and \emph{Hannah} most labelled boxes are on the person's principal track and most of the others on an extra identity of
the same person; on Titanic splits are the largest class and many boxes are missed.
Tracks that belong to someone else or to nobody in particular are rare on all three.
Most splits start when a person returns after more than a second away, typically after several seconds.
The bottom of \cref{tab:supp_splits} sorts them by the face of the new track.
In about half of them a usable face is there from the start but the link is not made, for example after the costume change of
\cref{fig:supp_qual_failure}b.
In about a third the new track never shows a usable face, because the person is seen from behind, far away or hidden (Mary in
\cref{fig:supp_qual_failure}d); these tracks are short.
In the rest the face appears only after the first 30 frames of the new track, when the online tracker no longer revises it.
Once a person is split, later returns go to either identity (\cref{sec:supp_reentry}).
The second, much rarer, failure is a wrong link between two similar-looking people (\cref{fig:supp_qual_failure}c); it is the
main failure only on DanceTrack, where the dancers look alike.

\paragraph{The other trackers.}
PHALP fails in the same way as PHALP++ but far more often: on TBBT and Titanic more of its boxes are on extra identities than on
the principal track.
Without the memory reader PHALP++ links more aggressively, and several times as many boxes end up on wrong or mixed tracks.
The end-to-end trackers fail differently: their largest class on TBBT is the mixed track, a track with no majority person,
because identities are handed on from one person to another (\cref{sec:supp_reentry}); they also miss more boxes on the edited
benchmarks.
The SAM~3 oracle almost never splits, since each prompt is one object, but its objects drift onto other people or are lost.
The difference matters for what can be done afterwards: a split can be repaired by merging two tracks, a mixed track only by tracking again.

\subsection{Offline clustering on top of PHALP++}
\label{sec:supp_cluster}

\begin{table*}[t]
\centering
\small
\caption{PHALP++ followed by offline clustering of its tracks (no ground truth), and the two oracle merges as upper bounds.
Strict IDF1 (\%, mean over clips), strict ID switches (IDs, summed over clips) and HOTA (TrackEval, as in \cref{tab:full}).
Top: the five benchmarks; bottom: the longest clips.}
\label{tab:supp_cluster}
\setlength{\tabcolsep}{4pt}
\resizebox{\linewidth}{!}{%
\begin{tabular}{@{}l rrr rrr rrr rrr rrr@{}}
\toprule
& \multicolumn{3}{c}{TBBT} & \multicolumn{3}{c}{\emph{Hannah}} & \multicolumn{3}{c}{Titanic} & \multicolumn{3}{c}{PoseTrack21} & \multicolumn{3}{c}{DanceTrack} \\
\cmidrule(lr){2-4}\cmidrule(lr){5-7}\cmidrule(lr){8-10}\cmidrule(lr){11-13}\cmidrule(l){14-16}
& IDF1 & IDs & HOTA & IDF1 & IDs & HOTA & IDF1 & IDs & HOTA & IDF1 & IDs & HOTA & IDF1 & IDs & HOTA \\
\midrule
PHALP++ (online) & 77.8 & 799 & 55.5 & 78.2 & 2321 & 62.4 & 36.1 & 150 & 30.2 & 72.4 & 398 & 62.3 & 59.6 & 1212 & 55.1 \\
+ offline clustering, faces only & 92.1 & 415 & 61.1 & 89.2 & 920 & 67.5 & 61.8 & 43 & 40.2 & 71.6 & 345 & 62.2 & 62.7 & 1088 & 56.9 \\
+ offline clustering, faces and appearance & 93.2 & 295 & 61.5 & 90.3 & 820 & 67.5 & 64.3 & 52 & 41.9 & 71.4 & 311 & 62.3 & 62.9 & 1074 & 57.1 \\
\midrule
Oracle merge, tracks with a face & 93.7 & 275 & 61.8 & 91.5 & 674 & 68.0 & 67.9 & 24 & 42.9 & 72.9 & 346 & 62.5 & 64.2 & 1065 & 57.2 \\
Oracle merge, all tracks & 95.3 & 73 & 62.6 & 94.5 & 312 & 69.1 & 77.3 & 22 & 49.5 & 74.5 & 201 & 63.3 & 67.1 & 935 & 58.4 \\
\bottomrule
\end{tabular}}

\vspace{4pt}
\begin{tabular}{@{}l rrr rrr rrr@{}}
\toprule
& \multicolumn{3}{c}{TBBT 20\,min} & \multicolumn{3}{c}{\emph{Hannah} 20\,min} & \multicolumn{3}{c}{Titanic 30\,min} \\
\cmidrule(lr){2-4}\cmidrule(lr){5-7}\cmidrule(l){8-10}
& IDF1 & IDs & HOTA & IDF1 & IDs & HOTA & IDF1 & IDs & HOTA \\
\midrule
PHALP++ (online) & 48.9 & 291 & 40.9 & 55.3 & 499 & 49.6 & 22.0 & 48 & 20.7 \\
+ offline clustering, faces only & 91.3 & 122 & 57.9 & 88.3 & 167 & 65.3 & 51.8 & 17 & 32.8 \\
+ offline clustering, faces and appearance & 92.1 & 87 & 58.3 & 89.0 & 152 & 65.3 & 54.5 & 20 & 33.9 \\
\midrule
Oracle merge, tracks with a face & 92.4 & 87 & 58.6 & 90.6 & 138 & 66.4 & 60.3 & 8 & 36.9 \\
Oracle merge, all tracks & 94.2 & 22 & 59.5 & 92.6 & 68 & 67.0 & 71.9 & 6 & 44.3 \\
\bottomrule
\end{tabular}
\end{table*}

Since the errors of PHALP++ are mostly splits, its output can be improved after the fact, when the whole clip is available.
We built such a step; it reads the output of the online tracker, which stores the face and appearance embedding of every
detection, and merges tracks.
It is an optional offline mode: every other number in the paper is from the online tracker.

\paragraph{Method.}
The nodes are the tracks of the online run; its links are kept and no track is divided.
A track with at least one face of quality $\geq 0.1$ is described by the quality-weighted mean of all its face embeddings.
Clusters are merged greedily, the pair with the most similar mean faces first, the mean recomputed over all faces of the merged
tracks, until no admissible pair reaches a cosine similarity of 0.30.
A pair is admissible if the two clusters are output as distinct boxes (IoU below 0.2) in at most 20 common frames.
More co-occurrence means two people, with one exception: if the mean faces are nearly identical ($\geq 0.6$) and the overlap is at
most 25\% of the shorter cluster, the two are merged, because then one of the tracks sat on a neighbour for part of its life.
A track without a usable face then joins a cluster if one of the cluster's tracks, seen at most 1{,}000 frames away, looks like it:
the mean appearance embeddings of the two track segments (one per shot, in the 96-dimensional space of the reader) have cosine
$\geq 0.8$, at least 0.1 above the best match in any other cluster.
If two merged tracks are output in the same frame, the box of the longer one is kept.

\paragraph{Results.}
With this configuration (\cref{tab:supp_cluster}), strict IDF1 rises from 77.8 to 93.2 on TBBT, from 78.2 to 90.3 on \emph{Hannah} and from
36.1 to 64.3 on Titanic, 88\%, 74\% and 68\% of the way to the oracle merge; strict ID switches fall from 799, 2{,}321 and
150 to 295, 820 and 52, and HOTA rises by 6.0, 5.1 and 11.7 points, through association (AssA 54.5 to 66.5, 62.9 to 72.3 and 20.9 to 39.3; DetA within 0.3 points).
The gain is largest where the online tracker loses most: on the 20-minute TBBT episodes and \emph{Hannah} clips strict IDF1 goes from
48.9 and 55.3 to 92.1 and 89.0, and on the 30-minute Titanic clips from 22.0 to 54.5.
Faces alone give 92.1, 89.2 and 61.8; appearance adds 1.1, 1.1 and 2.5 points.
The clustering is not free of errors: 31 of the 222 clusters it forms on TBBT, 34 of 158 on \emph{Hannah} and 35 of 468 on Titanic
contain tracks of two labelled people.
On DanceTrack it gives 3.3 points (59.6 to 62.9), and on PoseTrack21 it costs 1.0 (72.4 to 71.4;
29 clips better, 32 worse): the clips are a few seconds long, the faces are small, and a face similarity just above the threshold is
less reliable there, so the offline mode is meant for long edited video.
The result does not hinge on the threshold: between 0.15 and 0.60 strict IDF1 changes by at most 0.9, 1.8 and 2.3 points on TBBT,
\emph{Hannah} and Titanic (reported only).

\section{Titanic aggregation}
\label{sec:supp_titanic}

Please see \cref{tab:supp_titanic}

\begin{table}[t]
\centering
\caption{Titanic strict IDF1 (\%) under three aggregations: mean over all 80 clips, mean over the 29 clips with at least 50 labelled
boxes (main paper), and pooled over all clips (ID true positives, false positives and false negatives summed before computing IDF1).}
\label{tab:supp_titanic}
\small
\setlength{\tabcolsep}{4.5pt}
\begin{tabular}{@{}l c c c@{}}
\toprule
Method & all clips & $\geq$50 boxes & pooled \\
\midrule
PHALP++ (ours) & \textbf{26.6} & \textbf{36.1} & \textbf{33.8} \\
PHALP++ w/o memory reader & 17.9 & 27.4 & 24.7 \\
PHALP + face cue & 0.8 & 2.1 & 1.9 \\
PHALP & 0.9 & 2.4 & 1.6 \\
\midrule
MOTIP & 4.6 & 6.1 & 6.0 \\
MeMOTR & 6.6 & 10.8 & 9.7 \\
SambaMOTR & 6.2 & 12.1 & 10.7 \\
\midrule
SAM 3, GT-prompted (oracle) & 36.9 & 43.1 & 45.7 \\
\bottomrule
\end{tabular}
\end{table}

\section{Runtime and memory}
\label{sec:supp_runtime}

\begin{figure*}[t]
\centering
\includegraphics[width=\linewidth]{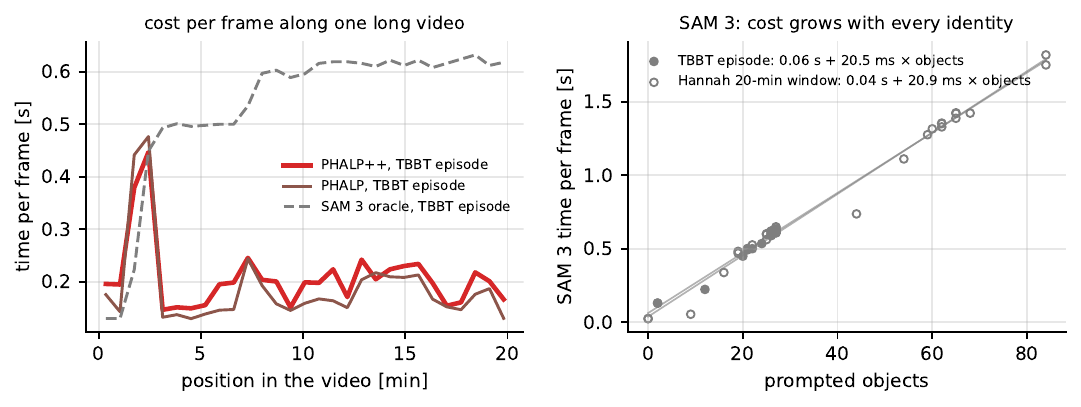}
\caption{\emph{Left:} time per frame along one long video, the full TBBT episode s01e04, all three methods timed separately under
the conditions of \cref{tab:supp_runtime}. PHALP++ and PHALP: median per 1000 frames of per-frame timestamps; a least-squares fit
gives $0.136 + 0.018\,n$ and $0.086 + 0.016\,n$ seconds for $n$ tracked people, with no dependence on the position in the video
($-0.0003$ and $-0.0006$\,s per 1000 frames). SAM~3 (prompted with the ground-truth boxes): mean per 1000 frames.
\emph{Right:} SAM~3's time per frame (one point per 1000 frames) against the number of prompted objects, which are never dropped,
on the TBBT episode (filled, up to 27 objects) and the 20-minute \emph{Hannah} window (open, up to 84); least-squares fits
$0.06 + 0.0205\,n$ and $0.04 + 0.0209\,n$ seconds.}
\label{fig:supp_cost}
\end{figure*}

All methods were timed under identical conditions: one job per GPU (NVIDIA RTX PRO 4000 Blackwell, 24\,GB), six dedicated cores of an
AMD EPYC 7352, nothing else running, and the benchmark configuration of every method unchanged.
The clips are windows of \emph{Hannah and Her Sisters} from the start of the film; because the film opens with titles, the shortest
windows contain almost nobody, so time per frame is not a pure function of clip length (last row of \cref{tab:supp_runtime}).
Times include model loading and, for PHALP++, the shot-detection pre-pass.
\Cref{fig:supp_cost} shows how the cost evolves along one long video, the full TBBT episode s01e04 (29{,}029 frames): PHALP++'s
time per frame depends on the number of people in view and not on the position in the video, whereas SAM~3's grows with every
person it is prompted with, by about 21\,ms per person on both TBBT and \emph{Hannah}, because it never drops an object.
Over the whole episode the tracking loop takes 0.215\,s per frame for PHALP++, 0.188\,s for PHALP and 0.534\,s for SAM~3
(2.5$\times$ PHALP++), which levels off at 0.62\,s once all 27 labelled people of the episode have been prompted.

\begin{table*}[t]
\centering
\caption{Runtime and memory. Throughput (fps) and real-time factor ($\times$\,RT) are measured on the 20-minute window (5-minute
window for the two variants run only there).}
\label{tab:supp_runtime}
\small
\setlength{\tabcolsep}{6pt}
\begin{tabular}{@{}l ccccc c c c c@{}}
\toprule
& \multicolumn{5}{c}{Time per frame (s) by clip length} & & & \multicolumn{2}{c}{Peak memory (GB)} \\
\cmidrule(lr){2-6}\cmidrule(lr){9-10}
Method & 1\,min & 2\,min & 5\,min & 10\,min & 20\,min & fps & $\times$\,RT & GPU & RAM \\
\midrule
PHALP++ (ours) & 0.166 & 0.119 & 0.242 & 0.368 & 0.331 & 3.0 & 0.13 & 3.5 & 9.4 \\
PHALP++ w/o reader & -- & -- & 0.237 & -- & -- & 4.2 & 0.18 & 3.0 & 4.4 \\
PHALP + face cue & -- & -- & 0.212 & -- & -- & 4.7 & 0.20 & 2.6 & 4.1 \\
PHALP & 0.139 & 0.086 & 0.172 & 0.253 & 0.229 & 4.4 & 0.18 & 2.1 & 8.1 \\
MOTIP & 0.131 & 0.106 & 0.093 & 0.089 & 0.087 & 11.5 & 0.48 & 1.3 & 2.3 \\
MeMOTR & 0.113 & 0.096 & 0.085 & 0.081 & 0.079 & 12.6 & 0.53 & 1.1 & 1.8 \\
SambaMOTR & 0.132 & 0.115 & 0.104 & 0.101 & 0.099 & 10.1 & 0.42 & 1.3 & 1.9 \\
SAM 3 (oracle) & 0.090 & 0.058 & 0.290 & 0.448 & 0.880 & 1.1 & 0.05 & 3.9 & 7.4 \\
\midrule
\emph{tracked people per frame} & 0.04 & 0.02 & 1.72 & 3.43 & 2.82 & & & & \\
\bottomrule
\end{tabular}
\end{table*}

